\PassOptionsToPackage{dvipsnames,table}{xcolor}
\documentclass{pinepaper}

\usepackage{marvosym}
\usepackage{algorithm}
\usepackage{algpseudocode}

\usepackage{pifont}
\usepackage{float}
\newcommand{\std}[1]{\,{\scriptsize$\pm$#1}}

\usepackage{placeins}
\usepackage{needspace}

\definecolor{gaingreen}{RGB}{0,135,60}
\newcommand{\gain}[1]{\,{\scriptsize\textcolor{gaingreen}{($\uparrow$#1)}}}

\title{LoopEngine: Recursive Self-Improvement of Generalist Robot Policies from Deployment Rollouts}

\author{%
Bofang~Jia\textsuperscript{1\textdagger},
Runxu~He\textsuperscript{1},
Xinyang~Song\textsuperscript{1},
Fengyin~Ke\textsuperscript{1},
Jingbo~Gao\textsuperscript{1},
Qi~Zhang\textsuperscript{1},
Wei~Xiao\textsuperscript{2},
Zhenyu~Wu\textsuperscript{3},
Haichao~Liu\textsuperscript{1},
Haoqian~Wang\textsuperscript{1},
Shizhe~Zhang\textsuperscript{1},
Jingsong~Liang\textsuperscript{1},
Yingqi~Zheng\textsuperscript{1},
Peizhi~Tang\textsuperscript{1},
Minghui~Lin\textsuperscript{4},
Yuquan~Xue\textsuperscript{1},
Xiaofeng~Wang\textsuperscript{5},
Zheng~Zhu\textsuperscript{6},
Wanhua~Li\textsuperscript{1},
Ziwei~Wang\textsuperscript{1\Letter}%
}

\date{%
  {\normalsize \mbox{\textsuperscript{1}Nanyang Technological University}, \mbox{\textsuperscript{2}Fudan University}, \mbox{\textsuperscript{3}Beijing University of Posts and Telecommunications}, \mbox{\textsuperscript{4}National University of Singapore}, \mbox{\textsuperscript{5}Tsinghua University}, \mbox{\textsuperscript{6}GigaAI}}\\[0.15em]
  {\small \textsuperscript{\textdagger}Project lead, \textsuperscript{\Letter}Corresponding author}}

\pinecrests{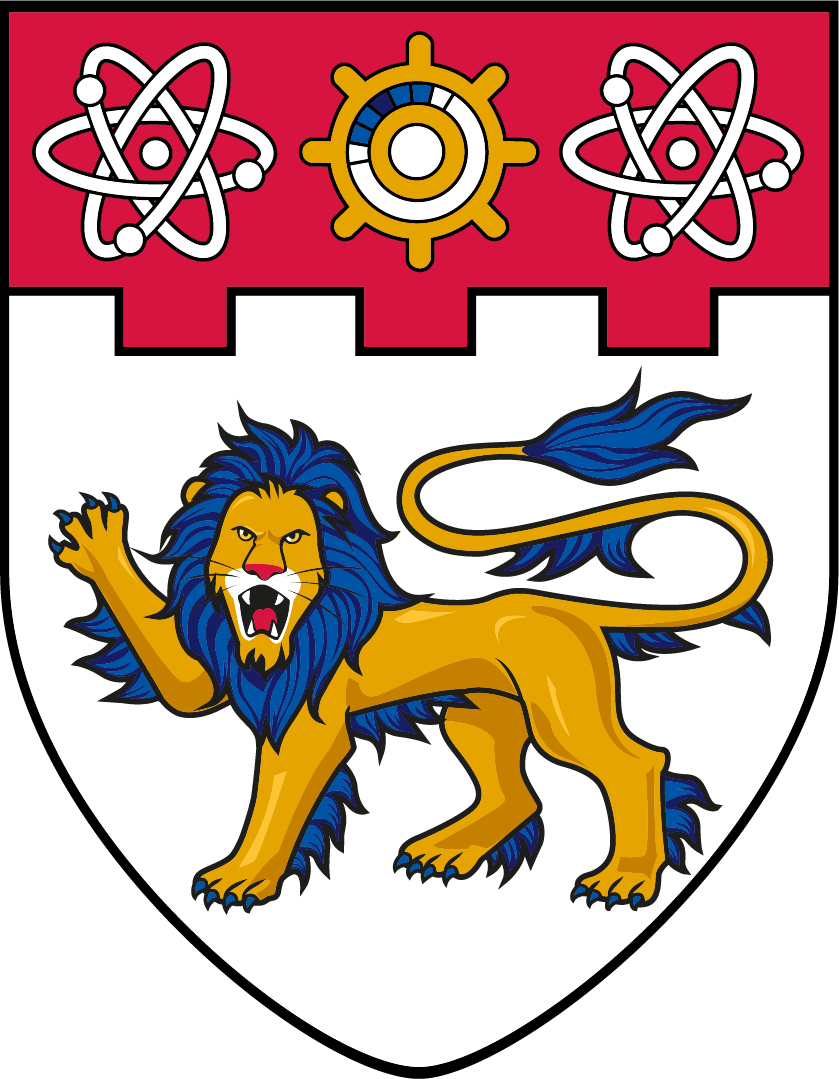,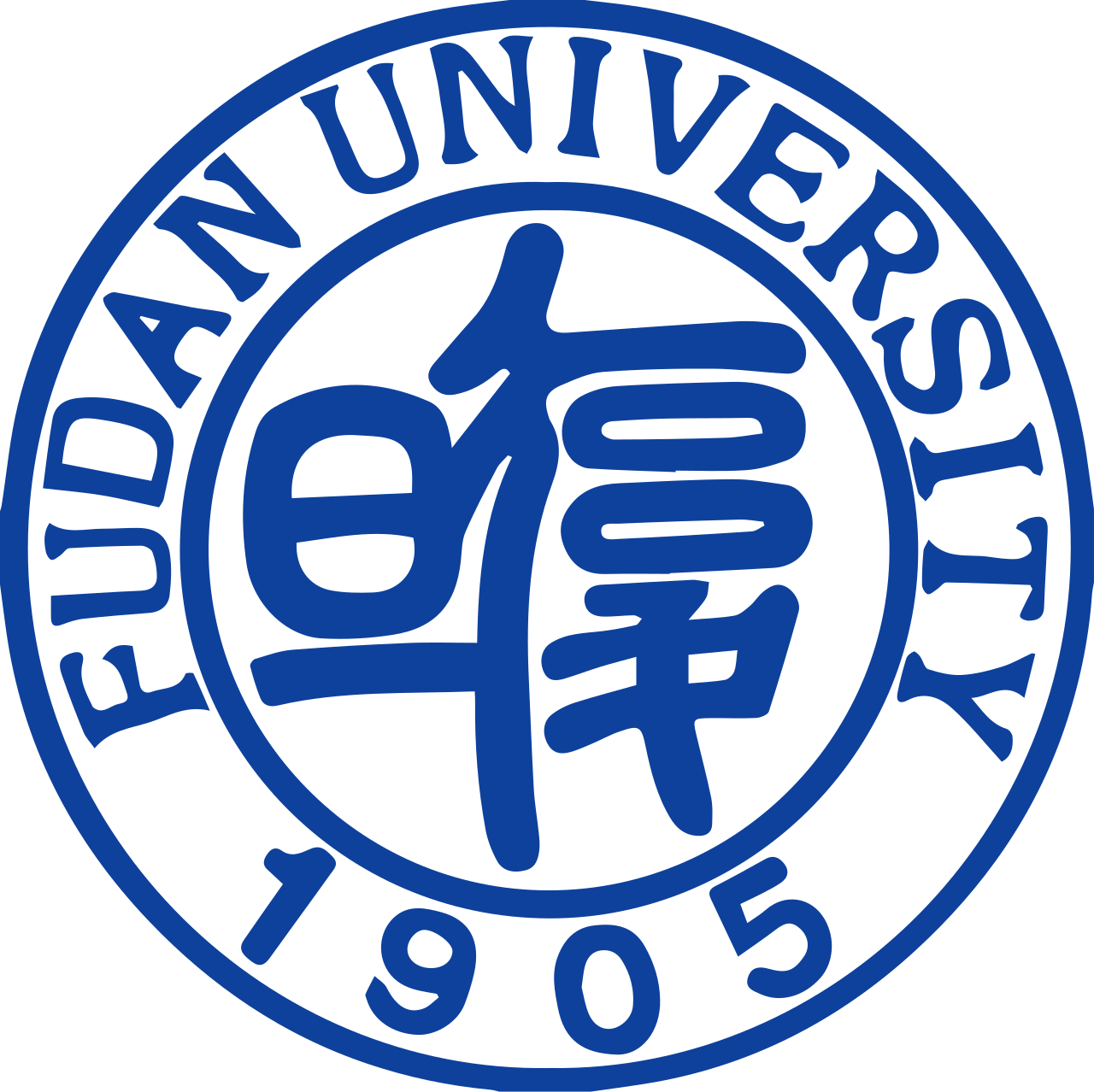,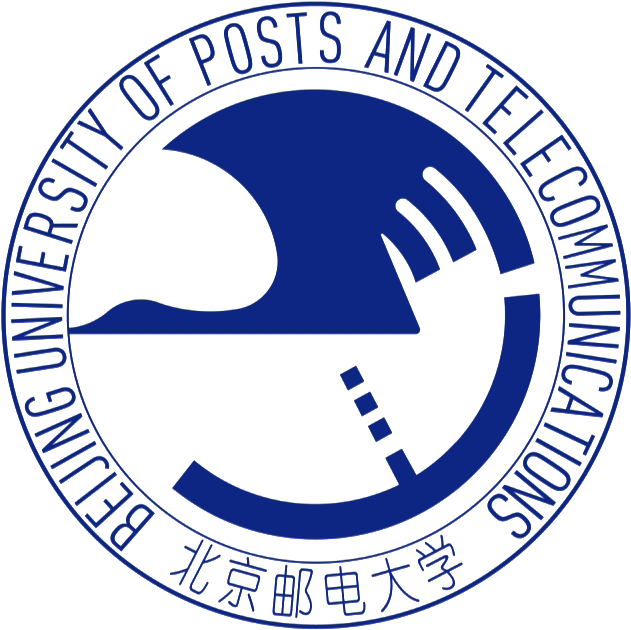,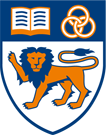,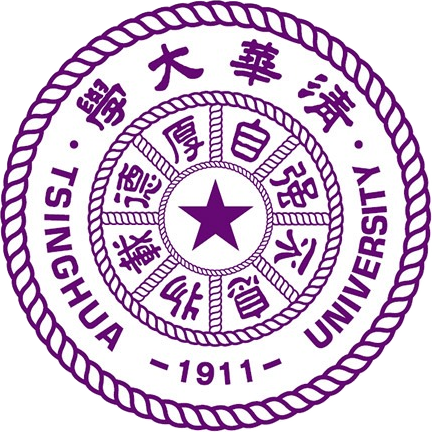,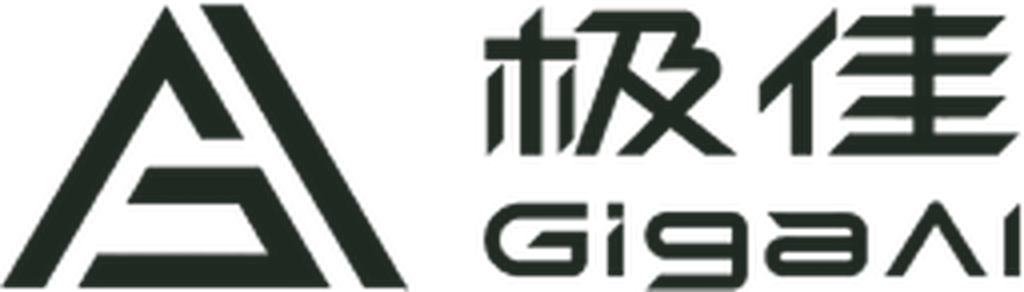}
\correspondence{\href{mailto:jiabofang@outlook.com}{jiabofang@outlook.com}, \href{mailto:ziwei.wang@ntu.edu.sg}{ziwei.wang@ntu.edu.sg}}
\codepage{https://github.com/BofangJia/LoopEngine}
\projectpage{https://bofangjia.github.io/LoopEngine/}
\hfpage{https://huggingface.co/collections/bofang1227/loopengine}

\begin{document}
\makepinetitle

\begin{pineabstract}

A deployed generalist robot policy continually produces rollouts that can be used to improve its performance.
The key question is how to train on these rollouts when they mix successes and failures. 
Imitating only the successful rollouts gives limited gain because they reflect behavior the policy already performs, whereas failed rollouts reveal where the policy still needs to improve. 
Existing post-training methods typically use the failures through learned value models or quality scores, yet these estimates are noisy and judge each rollout in isolation. 
We introduce LoopEngine, a recursive post-training framework that efficiently improves a generalist policy from both its successful and failed rollouts using only binary task results. 
LoopEngine first imitates successful rollouts and then learns from failed rollouts by comparing each task result with those of the other rollouts in its group. This comparison also includes the previous round, so it can still give feedback when all current results are identical.
The updated policy is redeployed to collect the next round. 
We evaluate LoopEngine across simulation benchmarks and real-world settings, where it consistently improves policy performance and enables effective post-training across both single-task and multitask manipulation settings.

\end{pineabstract}

\section{Introduction}
\label{sec:intro}

\begin{figure}[t]
    \centering
    \includegraphics[width=0.62\linewidth]{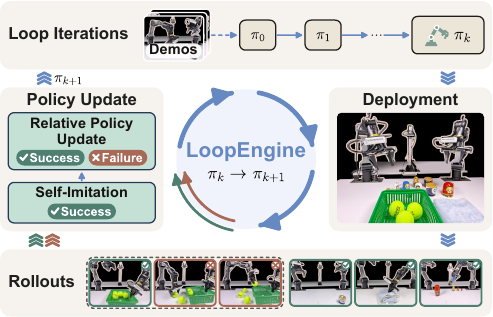}
    \caption{\textbf{LoopEngine recursively improves a generalist robot policy from its deployment rollouts.} Each round applies self-imitation on successful rollouts and then learns from failed rollouts through relative feedback with a cross-round reference. The updated policy is redeployed to collect the next round.}
    \label{fig:teaser}
\end{figure}

Deployment rollouts are a promising source of supervision for post-training generalist robot policies~\cite{bousmalis2023robocat,intelligence2025pi,wang2026learning,guo2026loopwam} because large-scale demonstrations cannot cover the full range of states that a policy visits during autonomous execution.
These rollouts offer two practical benefits.
First, they are on-policy samples of the deployment distribution and therefore cover exactly the states visited by the policy, including those where it fails.
Second, every rollout has a binary task result that does not need annotation, and deployment keeps producing new rollouts, so the policy can be updated and redeployed round after round.

\begin{figure*}[t]
    \centering
    \includegraphics[width=\textwidth]{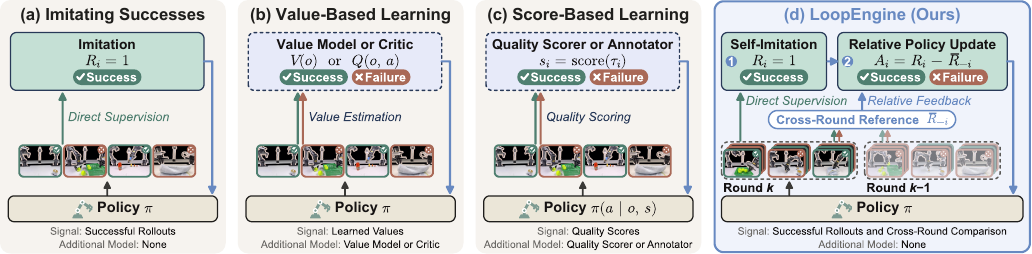}
    \caption{\textbf{Comparison of policy post-training from deployment rollouts.}
    Existing approaches rely only on successful rollouts or use failed rollouts through an additional value model or quality scorer.
    LoopEngine combines direct supervision from successful rollouts with relative feedback computed from a cross-round reference and does not need an additional model.
    Dashed boxes denote additional models, and each stack is a group of repeated rollouts.
    }
    \label{fig:paradigms}
\end{figure*}

However, the key question is how to train on these rollouts when they mix successes and failures.
Early approaches~\cite{oh2018self,bousmalis2023robocat} imitate only the successful rollouts.
This gives limited gain because these rollouts reflect behavior the policy already performs, whereas failed rollouts reveal where the policy still needs to improve.
Value-based methods~\cite{intelligence2025pi,wang2026learning,giridhar2026beyond} use the failures by learning a value model or a critic.
Online reinforcement learning methods~\cite{luo2025precise,xu2026rl,chen2025online} also learn a critic and require extensive and typically task-specific interaction.
Other methods~\cite{intelligence2604pi07,guo2026loopwam} rely on annotation or a quality scorer to assign each rollout a quality score and condition the policy on it.
As summarized in Figure~\ref{fig:paradigms}, these methods show that learning from failed rollouts improves the policy beyond imitating successes.

Despite this progress, these methods all rely on an additional model that estimates rollout quality.
This model must be trained from sparse binary task results, human annotation, or extensive interaction.
Quality scores are also difficult to define.
Discrete levels cannot describe how good a rollout is beyond its task result, and the same rollout receives different scores from different quality scorers or annotators.
As a result, the estimates are noisy and judge each rollout in isolation.
The model must also be retrained whenever the policy is updated, which makes every round of the closed loop less efficient.

To address this limitation, we introduce LoopEngine, a recursive post-training framework that efficiently improves a generalist policy from both its successful and failed rollouts using only binary task results.
Our key idea is to imitate successful rollouts and learn from failed rollouts by comparing task results instead of estimating rollout quality.
Each round deploys the policy to collect groups of repeated rollouts and records only the task result of each rollout.
We use the executed actions of successful rollouts as direct supervision through self-imitation, and we learn from failed rollouts through relative feedback from a group comparison~\cite{shao2024deepseekmath,tan2025interactive,li2026simplevla} of task results.
However, existing group comparisons use only the results of the current round and provide no feedback once all results in a group become identical.
Our comparison instead uses a cross-round reference pooled over the current and previous rounds.
A group with identical current results therefore still receives feedback when these results differ from those of the previous round.
As illustrated in Figure~\ref{fig:teaser}, the two forms of supervision are optimized in consecutive stages, and the updated policy is redeployed to collect the next round.
In this way, LoopEngine learns from both successes and failures without additional models or learned estimates of rollout quality.

We evaluate LoopEngine in simulation and on real robots and compare it with post-training methods based on imitation learning and reinforcement learning.
We further examine how the policy improves over successive rounds and how each component of LoopEngine contributes.
Our contributions are summarized below.

\begin{itemize}

    \item We introduce LoopEngine, a recursive post-training framework that efficiently improves a generalist robot policy from both its successful and failed rollouts using only binary task results and redeploys the updated policy in a closed loop.

    \item We combine self-imitation on successful rollouts with relative feedback from a cross-round reference that can still give feedback when all current results in a group are identical, and we optimize the two in consecutive stages.

    \item We show that LoopEngine consistently improves generalist policies in simulation and on real robots, including long-horizon manipulation and both single-task and multitask settings.

\end{itemize}

\section{Related Work}
\label{sec:related_work}

\subsection{Post-training Generalist Robot Policies}

Post-training of generalist robot policies has been explored through expert supervision and reinforcement learning.
Both need a learning signal that tells the policy which actions to reinforce and which to correct.
DAgger~\cite{ross2011reduction} collects expert actions for the states visited by the current policy and repeatedly updates the policy with this additional supervision.
Reinforcement learning methods such as RECAP~\cite{intelligence2025pi}, HIL-SERL~\cite{luo2025precise}, RL Token~\cite{xu2026rl}, and ROVE~\cite{xiao2026rove} instead estimate this signal with a value model or a critic.
Learning While Deploying~\cite{wang2026learning} uses value learning to update the policy, whereas Q-Planning~\cite{giridhar2026beyond} keeps the original policy frozen and uses learned action values to guide deployment.
These methods therefore depend on an expert or on a value model that must be trained from sparse binary task results and retrained whenever the policy is updated.
LoopEngine does not need expert actions or a value model because it learns directly from the binary task results of its own deployment rollouts.

\subsection{Learning from Deployment Rollouts}

Policy-generated experience can support further policy improvement.
The key question is how to train on this experience when it mixes successes and failures.
Self-Imitation Learning~\cite{oh2018self} reinforces an agent's past high-return decisions, while RoboCat~\cite{bousmalis2023robocat} uses self-generated robotic experience in later training iterations.
These works show that imitating successful rollouts is useful, but the gain is limited because they discard the failed rollouts, which reveal where the policy still needs to improve.
Other methods learn from both successful and failed rollouts but rely on information beyond the task result.
LoopWAM~\cite{guo2026loopwam} and $\pi_{0.7}$~\cite{intelligence2604pi07} condition the policy on quality scores or annotated quality labels, and RISE~\cite{yang2026rise} learns from imagined experience generated through predicted futures.
Such information requires manual labels, scoring rules, or learned world models, and rollout quality beyond the task result is difficult to define consistently across tasks and annotators.
LoopEngine instead relies only on binary task results that are defined for every task.
It uses successful rollouts as direct supervision and learns from failed rollouts by comparing task results with a cross-round reference.

\subsection{Policy Learning from Grouped Rollouts}

A binary task result carries little information about a single rollout and becomes a learning signal through comparison with other rollouts.
Group-relative methods~\cite{shao2024deepseekmath,pfrommer2025reinforcement,wang2026gr2po,ge2026vampo} update the policy by comparing sampled trajectories within a group instead of fitting a value baseline.
RIPT-VLA~\cite{tan2025interactive} and SimpleVLA-RL~\cite{li2026simplevla} apply group comparison of binary task results to online reinforcement learning of VLA policies~\cite{chen2025online,wang2026pi} and discard rollout groups with identical results.
Such groups become more frequent as the policy improves, so more and more of the collected rollouts are discarded.
To alleviate this problem, Prism-GRPO~\cite{deng2026prism} supplements such groups with a measure of rollout quality beyond the task result.
However, this measure is again an estimate of rollout quality, which is difficult to define consistently across tasks and annotators.
In contrast, LoopEngine can still learn from such groups without estimating rollout quality.
Successful rollouts supervise the policy directly, and a cross-round reference compares each group with its results in the previous round.

\section{Method}
\label{sec:method}

\begin{figure*}[t]
    \centering
    \includegraphics[width=\textwidth]{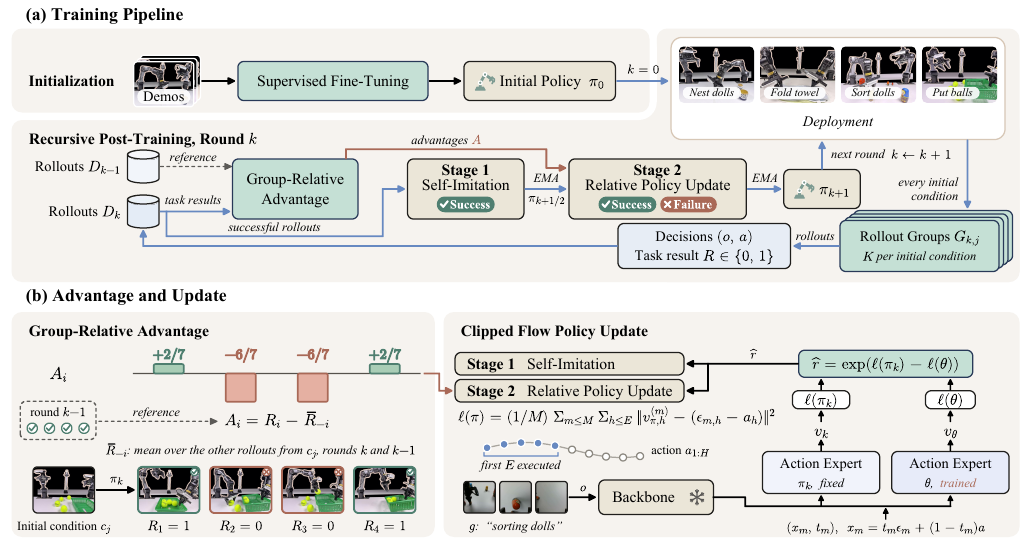}
    \caption{
        \textbf{LoopEngine training pipeline.}
        \textbf{(a)} Supervised fine-tuning initializes $\pi_0$.
        In round $k$, $\pi_k$ is repeatedly deployed to collect rollout groups with binary task results.
        Stage~1 performs self-imitation on successful rollouts.
        Stage~2 starts from the resulting EMA policy $\pi_{k+1/2}$ and performs a relative policy update with advantages from a cross-round reference.
        The EMA policy after Stage~2 becomes $\pi_{k+1}$ and is redeployed.
        \textbf{(b)} Relative advantages and the clipped objective with the flow-matching ratio proxy $\widehat r$.
    }
    \label{fig:pipeline}
\end{figure*}

We study recursive post-training of a pretrained generalist robot policy from deployment rollouts.
As illustrated in Figure~\ref{fig:pipeline}, each round deploys the current policy to collect groups of repeated rollouts and records only the task result of each rollout.
LoopEngine uses the successful rollouts as direct supervision and learns from the failed rollouts through relative feedback with a cross-round reference.
It optimizes the two in consecutive stages and then redeploys the updated policy.

\subsection{Problem Formulation}
\label{sec:problem_formulation}

Let $\pi_k(a_t \mid o_t,g)$ denote the policy deployed in round $k$, where $o_t$ is the visual observation together with the robot state at decision step $t$ and $g$ is the task instruction.
An initial condition $c_j=(g_j,s_{j,0})$ specifies a task instruction $g_j$ and an initial scene configuration $s_{j,0}$.
Executing a policy $\pi$ from $c_j$ produces a rollout $\tau=(o_0,a_0,\ldots,o_{T-1},a_{T-1},o_T)$ with binary task result $R(\tau)\in\{0,1\}$.

We measure deployment performance over a set of $N$ initial conditions by the expected task success rate
\begin{equation}
J_{\mathrm{dep}}(\pi)
=
\frac{1}{N}
\sum_{j=1}^{N}
\mathbb{E}_{\tau\sim p_{\pi}(\cdot\mid c_j)}
\left[R(\tau)\right],
\label{eq:deployment_objective}
\end{equation}
where $p_{\pi}(\tau\mid c_j)$ is the distribution of rollouts when $\pi$ is executed from $c_j$.

The current policy $\pi_k$ is deployed $K\geq2$ times from each initial condition $c_j$ in round $k$, and the resulting rollouts form the rollout group $G_{k,j}=\{\tau_{k,j}^{(i)}\}_{i=1}^{K}$.
We write $R_{k,j}^{(i)}=R(\tau_{k,j}^{(i)})$ for the task result of each rollout and $D_k=\{G_{k,j}\}_{j=1}^{N}$ for the rollouts collected in round $k$.
All rollouts use the standard inference procedure of the policy without additional exploration noise.

LoopEngine uses only the rollouts and their binary task results and trains no value model or quality scorer.
The goal is to improve $J_{\mathrm{dep}}$ over successive rounds.

\subsection{Direct Supervision and Relative Feedback}
\label{sec:supervision}

We obtain two forms of supervision directly from the task results of the rollout groups collected in round $k$.
Let $u=(j,i,t)$ index a decision retained for policy optimization in rollout $\tau_{k,j}^{(i)}$, with observation $o_u$ and action $a_u$.

\noindent\textbf{Direct supervision from successful rollouts.}
A successful rollout completes the task, so we use its executed actions as direct supervision.
The decisions of all successful rollouts in round $k$ form
\begin{equation}
S_k
=
\left\{
u=(j,i,t)
\;:\;
R_{k,j}^{(i)}=1
\right\}.
\label{eq:success_set}
\end{equation}
We imitate every successful rollout even when all rollouts in its group succeed.

\noindent\textbf{Relative feedback from group comparison.}
Failed rollouts cannot be imitated, so we learn from them by comparing task results.
We compare the task result of each rollout with a reference $\bar R_{k,j}^{(-i)}$ that averages the task results of other rollouts from $c_j$ and define the relative advantage as
\begin{equation}
A_{k,j}^{(i)}
=
R_{k,j}^{(i)}
-
\bar R_{k,j}^{(-i)}.
\label{eq:group_advantage}
\end{equation}
Because the task results are binary, successful rollouts have nonnegative advantages, whereas failed rollouts have nonpositive advantages.
Therefore, a positive advantage reinforces the actions of a rollout and a negative advantage corrects them without any estimate of rollout quality.
All decisions in a rollout share its advantage, and we write $A_u=A_{k,j}^{(i)}$ for decision $u=(j,i,t)$.
The decisions with nonzero relative feedback form
\begin{equation}
C_k
=
\left\{
u
\;:\;
A_u\neq 0
\right\}.
\label{eq:relative_set}
\end{equation}
A successful rollout also receives relative feedback when its reference contains failures.
A failed rollout receives only relative feedback.

\noindent\textbf{Cross-round reference.}
If the reference uses only the other current results~\cite{kool2019buy}, every advantage in a group with identical results is zero.
Such groups become more frequent as the policy improves.
We therefore also include the task results of the previous round, and the cross-round reference for $k>0$ is
\begin{equation}
\bar R_{k,j}^{(-i)}
=
\frac{
\sum_{q\neq i}R_{k,j}^{(q)}
+
\sum_{q=1}^{K}R_{k-1,j}^{(q)}
}{
2K-1
}.
\label{eq:matched_reference}
\end{equation}
The previous-round term is omitted for $k=0$, and the reference then averages the remaining $K-1$ current results.
We use only the task results of the previous round and do not replay its actions.
The other current rollouts are sampled independently and the previous-round results are fixed before round $k$ is collected, so the reference is independent of the rollout it evaluates and acts as a baseline that leaves the expected policy gradient unchanged.
Let $p_{k,j}=\frac{1}{K}\sum_{i=1}^{K}R_{k,j}^{(i)}$ denote the empirical success rate of $G_{k,j}$.
The relative advantage for $k>0$ can be written as
\begin{equation}
A_{k,j}^{(i)}
=
\tfrac{2K}{2K-1}\big(R_{k,j}^{(i)}-p_{k,j}\big)
+\tfrac{K}{2K-1}\big(p_{k,j}-p_{k-1,j}\big).
\label{eq:group_progress}
\end{equation}
The first term compares a rollout with its current group.
The second term is the same for all rollouts in the group.
It is positive when the group succeeds more often than in the previous round and negative when it succeeds less often.
A group with identical current results still receives relative feedback when these results differ from those of the previous round.
This feedback reinforces a group whose rollouts all succeed and suppresses a group whose rollouts all fail, and the expected update follows the gradient of the success probability from $c_j$ in both cases.
The cross-round reference averages $2K-1$ task results instead of $K-1$ and is therefore more accurate when the policy changes little between rounds.
The supplementary material gives the derivation.

\subsection{Clipped Policy Update}
\label{sec:update}

We optimize both forms of supervision with the same clipped objective on the executed actions.

\noindent\textbf{Flow-matching ratio proxy.}
The policy consists of a pretrained backbone and a flow-matching action expert.
The action expert outputs an action $a_u=(a_{u,1},\ldots,a_{u,H})$ over $H$ steps at each decision $u$, and the policy executes the first $E_u\le H$ steps before the next decision.
Since exact action likelihoods are expensive to evaluate for flow-matching policies, we follow FPO~\cite{mcallister2026flow} and construct a ratio proxy from conditional flow-matching losses on the executed steps.
We draw $M$ flow times and noise samples $(t_m,\epsilon_m)$ for decision $u$, form the noised actions $x_m=t_m\epsilon_m+(1-t_m)a_u$, and define
\begin{equation}
\ell(\pi;u)
=
\frac{1}{M}\sum_{m=1}^{M}\sum_{h=1}^{E_u}
\big\|v^{(m)}_{\pi,h}-(\epsilon_{m,h}-a_{u,h})\big\|^2,
\label{eq:flow_loss}
\end{equation}
where $v^{(m)}_{\pi,h}$ is the velocity predicted by $\pi$ for step $h$ at noised action $x_m$ and flow time $t_m$ conditioned on $o_u$ and $g_j$.
The flow-matching ratio proxy between a candidate policy $\pi_\theta$ and the collecting policy $\pi_k$ is
\begin{equation}
\widehat r_u(\theta)
=
\exp\big(\ell(\pi_k;u)-\ell(\pi_\theta;u)\big),
\label{eq:ratio_proxy}
\end{equation}
where both losses use the same draws of $(t_m,\epsilon_m)$.
The proxy exceeds one when the candidate policy fits the executed action better than $\pi_k$ and falls below one otherwise.
The candidate policy $\pi_\theta$ keeps the backbone of $\pi_k$ frozen, and $\theta$ denotes the parameters of its action expert.

\noindent\textbf{Clipped objective.}
We reuse the rollouts collected by $\pi_k$ over many updates, so we limit how strongly each decision can drive the update.
We use the per-decision clipped objective
\begin{equation}
\varphi(\widehat r,z)=\min\big(\widehat r z,\operatorname{clip}(\widehat r,1-\kappa,1+\kappa)z\big),
\label{eq:clipped_objective}
\end{equation}
where $\kappa$ is the clipping range and $z$ is the learning signal of the decision.
Maximizing $\varphi$ raises the ratio of the executed action under a positive signal and lowers it under a negative signal, and the clipping removes this incentive once the ratio passes $1+\kappa$ or $1-\kappa$ respectively.
Direct supervision uses $z=1$ for the decisions in $S_k$, and relative feedback uses $z=A_u$ for the decisions in $C_k$.

\noindent\textbf{Trust region.}
However, the clipping acts on each decision separately and does not limit the overall change of the policy.
Therefore, we add a trust region measured in velocity space, which requires no action likelihoods.
We center the trust region of a stage on the policy $\pi$ from which the stage starts and measure the distance between a candidate $\pi_\theta$ and $\pi$ as
\begin{equation}
d(\theta;\pi)
=
\mathbb{E}_{u\sim\nu_k,\,m}
\big\|v^{(m)}_\theta-v^{(m)}_\pi\big\|^2,
\label{eq:velocity_distance}
\end{equation}
where both velocities are evaluated at a noised action $x_m$ and flow time $t_m$ drawn as for Eq.~\eqref{eq:flow_loss} and conditioned on $o_u$ and $g_j$, and $\nu_k$ samples a rollout uniformly from $D_k$ and then one decision from that rollout.
Here $\|\cdot\|^2$ denotes the mean squared difference over all elements of the predicted action, including the steps that are not executed.
Because $\nu_k$ covers all rollouts in $D_k$, the trust region also constrains the policy on decisions that are not optimized.
Each update maximizes its clipped objective minus the normalized penalty $\lambda d/\delta$, where $\lambda$ is the penalty weight and $\delta$ is the trust-region radius.
A stage ends once the average distance of its EMA policy over recent updates reaches $\delta$.

\subsection{Two-Stage Optimization and Redeployment}
\label{sec:optimization}

We optimize the two forms of supervision in two consecutive stages, and each stage has its own trust region.

\noindent\textbf{Two-stage optimization.}
A single stage would keep both forms of supervision inside one trust region centered on $\pi_k$.
Two stages let the relative policy update start from the result of self-imitation instead of being pulled back toward $\pi_k$.
Stage~1 starts from $\pi_k$ and performs self-imitation on the decisions in $S_k$ for at most one epoch, and its EMA policy defines the intermediate policy $\pi_{k+1/2}$.
Stage~2 starts from $\pi_{k+1/2}$ with a reinitialized optimizer and EMA policy and performs the relative policy update on the decisions in $C_k$ for at most a fixed number of epochs.
We write $d_k(\theta)=d(\theta;\pi_k)$ and $d_{k+1/2}(\theta)=d(\theta;\pi_{k+1/2})$, and the two stages maximize
\begin{equation}
\begin{aligned}
J^{(1)}_k(\theta)
&=
w\,\widehat{\mathbb{E}}_{u\in S_k}
\big[\varphi(\widehat r_u(\theta),1)\big]
-\tfrac{\lambda}{\delta}\,d_k(\theta),\\
J^{(2)}_k(\theta)
&=
\widehat{\mathbb{E}}_{u\in C_k}
\big[\varphi(\widehat r_u(\theta),A_u)\big]
-\tfrac{\lambda}{\delta}\,d_{k+1/2}(\theta),
\end{aligned}
\label{eq:two_stage}
\end{equation}
where $\widehat{\mathbb{E}}$ denotes a minibatch average over the indicated set and the weight $w=|S_k|/|C_k|$ scales the contribution of each stage with the number of decisions it covers.
The trust region is centered on $\pi_k$ in Stage~1 and on $\pi_{k+1/2}$ in Stage~2, whereas the ratio proxy $\widehat r_u(\theta)$ remains relative to the collecting policy $\pi_k$ in both stages.
If the ratio of a successful decision has already reached $1+\kappa$ in Stage~1, its objective cannot increase further in Stage~2.
Stage~2 therefore focuses on the failed rollouts and on the successful decisions whose ratio is still below $1+\kappa$.

\noindent\textbf{Recursive deployment.}
The EMA policy after Stage~2 defines $\pi_{k+1}$, which is redeployed to collect $D_{k+1}$.
The task results in $D_k$ are kept for the cross-round reference of round $k+1$ in Eq.~\eqref{eq:matched_reference}.
Round $k+1$ then applies the same two stages to $D_{k+1}$ and closes the loop.
LoopEngine trains only the policy in every round and does not need an additional model that estimates rollout quality.

\section{Experiments}
\label{sec:experiments}

In this section, we design experiments to address the following research questions (\textbf{RQs}):\\
\textbf{RQ1.}
Does LoopEngine improve a generalist policy over successive rounds, and how does it compare with other methods that learn from deployment rollouts?\\
\textbf{RQ2.}
How do direct supervision, relative feedback, and the cross-round reference each contribute to policy improvement?\\
\textbf{RQ3.}
How does two-stage optimization compare with applying both forms of supervision in a single stage?\\
\textbf{RQ4.}
Does redeploying the updated policy in every round improve it more than continued optimization on a fixed set of rollouts?\\
\textbf{RQ5.}
Does LoopEngine improve real-robot policies in single-task and multitask settings, and how does it compare with interactive imitation learning and reinforcement learning methods?

\subsection{Experimental Setup}
\label{sec:experimental_setup}

\noindent\textbf{Benchmarks.}
We evaluate LoopEngine on LIBERO~\cite{liu2023libero}, RoboTwin~2.0~\cite{chen2025robotwin}, and real-world manipulation tasks, and we post-train one policy jointly on all tasks of each simulation benchmark.
LIBERO contains 40 tasks in the Spatial, Object, Goal, and Long suites with 50 initial conditions per task, and each round deploys the policy from every initial condition.
RoboTwin~2.0 contains 50 bimanual tasks under clean and randomized settings.
Each round deploys the policy from a fixed set of 100 initial conditions per task and setting, whereas evaluation uses 100 different initial conditions with unseen textures and instructions.

\begin{figure}[t]
    \centering
    \includegraphics[width=0.62\linewidth]{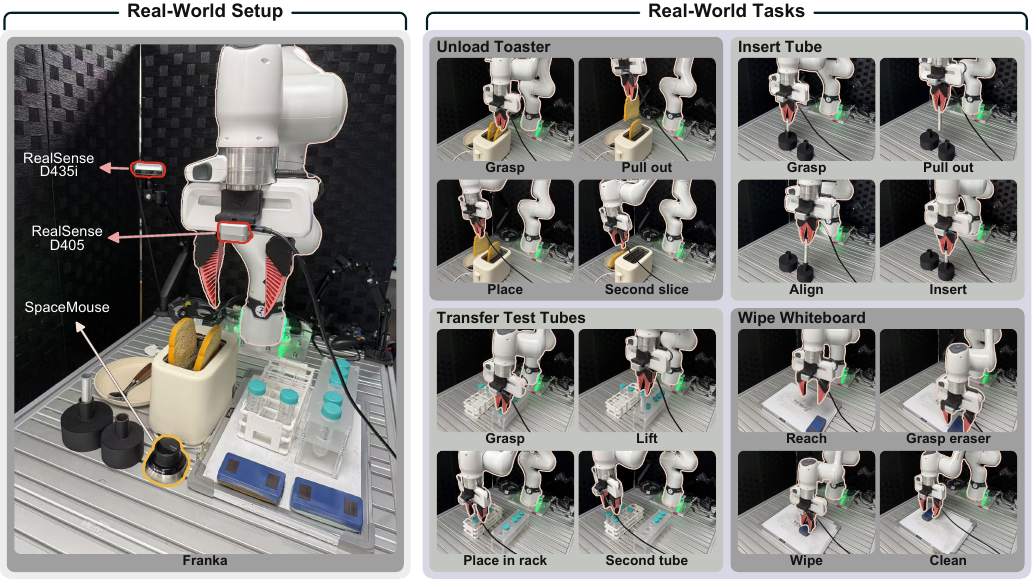}
    \caption{
        \textbf{Real-world setup and tasks on the Franka platform.}
        }
    \label{fig:franka}
\end{figure}

\begin{figure*}[t]
    \centering
    \includegraphics[width=\textwidth]{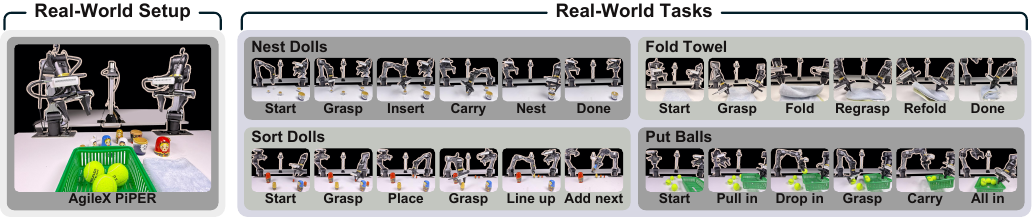}
    \caption{
        \textbf{Real-world setup and tasks on the AgileX PiPER platform.}
        }
    \label{fig:piper}
\end{figure*}

\noindent\textbf{Real-world tasks.}
Real-world experiments use two platforms with 100 demonstrations per task.
We use the AgileX PiPER platform in Figure~\ref{fig:piper} to examine whether recursive post-training scales from a single task to multiple tasks.
The single-task setting post-trains a separate policy for each of four tasks, whereas the multitask setting post-trains one policy shared by all four tasks.
We use the Franka platform in Figure~\ref{fig:franka} to compare LoopEngine with interactive imitation learning and reinforcement learning methods on four further tasks.
Each real-world initial condition is an object layout that the operator arranges by hand before every rollout, so the exact object poses vary across rollouts.

\noindent\textbf{Base models.}
We apply LoopEngine to the vision-language-action model $\pi_{0.5}$~\cite{intelligence2025pi_} and the world action model Long-WAM~\cite{huang2026long}.
Both models generate actions with a flow-matching action expert.
LIBERO and Franka experiments use $\pi_{0.5}$, and RoboTwin~2.0 and PiPER experiments use both models.
We fine-tune each base model on the demonstrations of each benchmark and use the resulting SFT policy as the initial policy $\pi_0$.

\noindent\textbf{Baselines.}
The baselines cover the paradigms in Figure~\ref{fig:paradigms}.
The success-only baseline follows RoboCat~\cite{bousmalis2023robocat} and imitates only the successful rollouts.
The score-based baseline trains a quality scorer to assign each rollout a quality score, conditions the policy on this score as in LoopWAM~\cite{guo2026loopwam} and $\pi_{0.7}$~\cite{intelligence2604pi07}, trains on all rollouts, and is deployed with the highest score.
Both baselines start from the same SFT policy as LoopEngine and are post-trained for the same number of rounds, where each round redeploys the updated policy to collect the same number of rollouts as LoopEngine.
Table~\ref{tab:libero} additionally lists online reinforcement learning methods~\cite{li2026simplevla,chen2025online,wang2026pi} with the results reported in their papers.
The Franka comparisons include DAgger~\cite{ross2011reduction} with expert supervision, RL Token~\cite{xu2026rl}, and Q-Planning~\cite{giridhar2026beyond}.
All Franka methods start from the same SFT policy and use the same total number of rollouts.

\noindent\textbf{Evaluation.}
We report the task success rate of the deployed policy after each round and take the final round as the primary result.
Simulation collection draws new random seeds in every round, whereas evaluation uses one fixed seed that is shared across rounds and methods and differs from all collection seeds.
Evaluation rollouts are never used for training.
All real-world methods are evaluated under the same object layouts.
PiPER policies are evaluated with 20 trials per task and additionally from out-of-distribution object placements.
Franka results are averaged over three seeds with 50 trials per task for each seed.

\subsection{Recursive Improvement in Simulation}
\label{sec:exp_simulation}

\begin{figure}[t]
    \centering
    \includegraphics[width=0.62\linewidth]{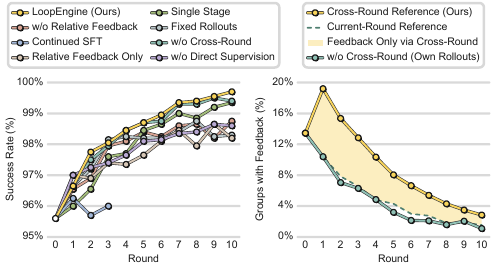}
    \caption{
        \textbf{Analysis of LoopEngine on LIBERO.}
        \textbf{(a)} Success rate over rounds for LoopEngine and its variants.
        \textbf{(b)} Percentage of rollout groups with relative feedback.
    }
    \label{fig:analysis}
\end{figure}

\noindent\textbf{Deployment rollouts improve a generalist policy.}
Table~\ref{tab:libero} shows that the policy improves on every suite and that the largest gain occurs on the Long suite.
Figure~\ref{fig:analysis}(a) further shows that the success rate increases in every round.
Direct supervision reinforces the behavior that already succeeds and raises the success rate on every suite.
Relative feedback corrects the failures that imitation leaves unresolved.
Most failures of the SFT policy occur in the Long suite, so the largest gain appears there without any task-specific weighting.

\begin{table}[t]
\centering
\caption{
\textbf{Success rates (\%) on LIBERO.}
Results of per-suite online reinforcement learning are taken from the original papers.
Bold and underline mark the best and second-best results.
}
\label{tab:libero}
\small
\setlength{\tabcolsep}{3pt}
\resizebox{\ifdim\width>\linewidth\linewidth\else\width\fi}{!}{%
\begin{tabular}{lcccccc}
\toprule
\textbf{Method} & \textbf{Base Model} & \textbf{Spatial} & \textbf{Object} & \textbf{Goal} & \textbf{Long} & \textbf{Avg.} \\
\midrule
\multicolumn{7}{l}{\textbf{\textit{Imitation Learning}}} \\
SFT Policy & $\pi_{0.5}$ & 98.2 & 99.4 & 95.6 & 89.2 & 95.6 \\
\midrule
\multicolumn{7}{l}{\textbf{\textit{Per-Suite Online Reinforcement Learning}}} \\
SimpleVLA-RL~\cite{li2026simplevla} & OpenVLA-OFT & 99.4 & 99.1 & 99.2 & \underline{98.5} & \underline{99.1} \\
$\pi_{\texttt{RL}}$ (Flow-SDE)~\cite{chen2025online} & $\pi_{0.5}$ & 99.6 & \textbf{100.0} & 98.8 & 93.0 & 97.9 \\
$\pi_{\texttt{RL}}$ (Flow-Noise)~\cite{chen2025online} & $\pi_{0.5}$ & 99.6 & \textbf{100.0} & \underline{99.6} & 94.0 & 98.3 \\
$\pi$-StepNFT~\cite{wang2026pi} & $\pi_{0.5}$ & 97.8 & \textbf{100.0} & 98.2 & 79.8 & 94.0 \\
$\pi$-StepNFT (Critic)~\cite{wang2026pi} & $\pi_{0.5}$ & 98.0 & 99.3 & 98.2 & 88.4 & 96.0 \\
\midrule
\multicolumn{7}{l}{\textbf{\textit{Recursive Post-Training}}} \\
Success-Only & $\pi_{0.5}$ & \textbf{100.0} & \underline{99.8} & \underline{99.6} & 95.6 & 98.8 \\
Score-Based & $\pi_{0.5}$ & \underline{99.8} & \textbf{100.0} & 99.4 & 96.8 & 99.0 \\
\textbf{LoopEngine (Ours)} & $\pi_{0.5}$ & \textbf{100.0} & \textbf{100.0} & \textbf{100.0} & \textbf{98.8} & \textbf{99.7} \\
\bottomrule
\end{tabular}%
}
\end{table}

\begin{table}[t]
\centering
\caption{
\textbf{Success rates (\%) on RoboTwin~2.0.}
Results are averaged over 50 tasks under unseen textures and instructions.
Arrows denote the improvement over the SFT policy with the same base model.
Bold and underline mark the best and second-best results for each base model.
}
\label{tab:robotwin}
\small
\setlength{\tabcolsep}{3pt}
\resizebox{\ifdim\width>\linewidth\linewidth\else\width\fi}{!}{%
\begin{tabular}{lcccc}
\toprule
\textbf{Method} & \textbf{Base Model} & \textbf{Clean} & \textbf{Randomized} & \textbf{Avg.} \\
\midrule
\multicolumn{5}{l}{\textbf{\textit{Imitation Learning}}} \\
SFT Policy & $\pi_{0.5}$ & 82.78 & 84.52 & 83.65 \\
SFT Policy & Long-WAM & 94.70 & 93.92 & 94.31 \\
\midrule
\multicolumn{5}{l}{\textbf{\textit{Recursive Post-Training}}} \\
Success-Only & $\pi_{0.5}$ & 84.72\gain{1.94} & 86.42\gain{1.90} & 85.57\gain{1.92} \\
Score-Based & $\pi_{0.5}$ & \underline{87.68}\gain{4.90} & \underline{88.50}\gain{3.98} & \underline{88.09}\gain{4.44} \\
\textbf{LoopEngine (Ours)} & $\pi_{0.5}$ & \textbf{88.72}\gain{5.94} & \textbf{89.96}\gain{5.44} & \textbf{89.34}\gain{5.69} \\
\textbf{LoopEngine (Ours)} & Long-WAM & \textbf{95.70}\gain{1.00} & \textbf{94.86}\gain{0.94} & \textbf{95.28}\gain{0.97} \\
\bottomrule
\end{tabular}%
}
\end{table}

\noindent\textbf{Failed rollouts provide additional supervision.}
The success-only baseline discards failed rollouts and leaves the largest gap to LoopEngine on the Long suite because imitating successful rollouts cannot reveal which actions lead to failure.
The score-based baseline also trains on the failed rollouts and achieves a higher average success rate than the success-only baseline on both benchmarks.
However, it uses the failures through quality scores that are noisy and judge each rollout in isolation.
LoopEngine instead uses both successful and failed rollouts efficiently by comparing their task results with a cross-round reference, and it outperforms the score-based baseline without training a quality scorer.

\noindent\textbf{Comparison with online reinforcement learning.}
The online reinforcement learning methods in Table~\ref{tab:libero} post-train a separate policy for each suite, whereas LoopEngine post-trains one policy on all 40 tasks and still achieves the highest success rate on every suite and on average.
LoopEngine reaches this result with about 150 GPU hours on A100 GPUs, whereas these online reinforcement learning methods require more than a thousand GPU hours.

\noindent\textbf{Generality across base models and scenes.}
LoopEngine needs only binary task results and the flow-matching loss of the action expert, so we apply the same objective with the same hyperparameters to $\pi_{0.5}$ and Long-WAM without modification.
Table~\ref{tab:robotwin} shows that the success rate of both models increases in the clean and randomized settings of RoboTwin~2.0, and LoopEngine with $\pi_{0.5}$ outperforms both baselines.
Evaluation uses unseen textures and instructions, so the improvement is not specific to the initial conditions used for collection.
We post-train one policy on all tasks and both settings, which shows that LoopEngine scales to a large and diverse task set without task-specific tuning.

\noindent\textbf{Summary.} These results answer \textbf{RQ1}. LoopEngine improves a generalist policy on different benchmarks and with different base models, and it outperforms post-training methods that discard failed rollouts or condition the policy on quality scores.

\subsection{Analysis of LoopEngine}
\label{sec:exp_analysis}

We analyze the design of LoopEngine on LIBERO.
Figure~\ref{fig:analysis}(a) compares it with variants that remove or change its components.
Continued SFT trains on the demonstrations for as many samples as three rounds of LoopEngine and stays close to the SFT policy, so the gain comes from the deployment rollouts.

\noindent\textbf{Direct supervision and relative feedback are both needed.}
The variant without relative feedback cannot correct the failures that remain after imitation and improves little after the first few rounds.
The variant without direct supervision learns only from the groups that receive relative feedback and stays below LoopEngine from the second round on.
The variant with relative feedback only further replaces the cross-round reference with the current-round reference of existing group comparisons~\cite{tan2025interactive,li2026simplevla} and ends with the lowest success rate of the three.
LoopEngine uses both forms of supervision and achieves a higher success rate than these variants in every later round.

\noindent\textbf{The cross-round reference gives feedback to more groups.}
Figure~\ref{fig:analysis}(b) compares the cross-round reference with a current-round reference on the same rollouts.
More rollout groups have identical results and lose relative feedback under the current-round reference as the policy improves, and the variant trained without the cross-round reference shows the same decline on its own rollouts.
The cross-round reference gives relative feedback to about twice as many groups from the first round on, and it uses only the task results of the previous round without additional rollouts.
LoopEngine matches or exceeds the variant without the cross-round reference in every round and ends with a higher success rate.

\noindent\textbf{Two stages outperform a single stage.}
Two-stage optimization achieves a higher success rate than the single-stage variant in every round.
A single stage keeps both forms of supervision inside one trust region, whereas two stages let the relative policy update start from the result of self-imitation.

\noindent\textbf{Redeployment provides further improvement.}
The variant with fixed rollouts keeps training on the rollouts collected by $\pi_0$, improves little after the third round, and falls behind LoopEngine.
New rollouts show which failures remain after each update and provide new task results for the cross-round reference.

\noindent\textbf{Summary.} These results answer \textbf{RQ2}, \textbf{RQ3}, and \textbf{RQ4}. Direct supervision, relative feedback, and redeployment each raise the success rate, two stages outperform a single stage, and the cross-round reference gives relative feedback to more groups.

\subsection{Real-World Experiments}
\label{sec:exp_real}

\begin{table}[t]
\centering
\caption{
\textbf{Success rates (\%) on the Franka tasks.}
Results are the mean and standard deviation over three seeds with 50 trials per seed.
Expert and Value indicate whether a method uses expert supervision or a value model.
Bold and underline mark the best and second-best results.
}
\label{tab:franka}
\small
\setlength{\tabcolsep}{3pt}
\resizebox{\ifdim\width>\linewidth\linewidth\else\width\fi}{!}{%
\begin{tabular}{lccccccc}
\toprule
\textbf{Method} & \textbf{Expert} & \textbf{Value} & \textbf{Test Tubes} & \textbf{Toaster} & \textbf{Whiteboard} & \textbf{Tube} & \textbf{Avg.} \\
\midrule
SFT Policy & \ding{55} & \ding{55} & 27.3\std{2.3} & \underline{86.0}\std{2.0} & \underline{72.7}\std{8.1} & 6.7\std{3.1} & 48.2\std{1.9} \\
\midrule
DAgger~\cite{ross2011reduction} & \ding{51} & \ding{55} & 46.7\std{9.5} & 32.7\std{7.6} & 63.3\std{8.3} & 0.7\std{1.2} & 35.8\std{6.4} \\
RL Token~\cite{xu2026rl} & \ding{55} & \ding{51} & 14.0\std{0.0} & 50.0\std{5.3} & 64.0\std{17.1} & 4.7\std{1.2} & 33.2\std{4.5} \\
Q-Planning~\cite{giridhar2026beyond} & \ding{55} & \ding{51} & \underline{69.3}\std{6.1} & 78.0\std{9.2} & 44.7\std{18.0} & \textbf{39.3}\std{15.1} & \underline{57.8}\std{5.3} \\
\midrule
\textbf{LoopEngine (Ours)} & \ding{55} & \ding{55} & \textbf{74.0}\std{7.2} & \textbf{94.0}\std{3.5} & \textbf{80.7}\std{8.1} & \textbf{39.3}\std{2.3} & \textbf{72.0}\std{1.0} \\
\bottomrule
\end{tabular}%
}
\end{table}

\begin{figure}[t]
    \centering
    \includegraphics[width=0.62\linewidth]{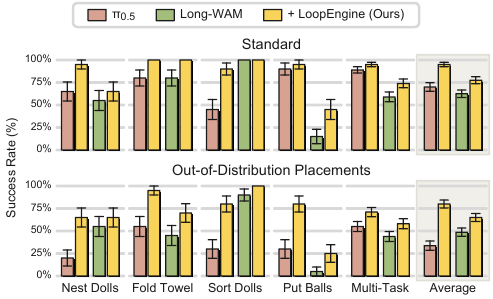}
    \caption{
    \textbf{Real-world results on the AgileX PiPER platform.}
    Each yellow bar shows the success rate after LoopEngine for the base model on its left.
    The bottom row evaluates out-of-distribution object placements.
    }
    \label{fig:real-rsi}
\end{figure}

\noindent\textbf{Improvement on real robots.}
Figure~\ref{fig:real-rsi} reports the PiPER results of $\pi_{0.5}$ and Long-WAM before and after LoopEngine.
LoopEngine improves both base models in the single-task setting and also improves the multitask policy, which shows that it scales from a single task to multiple tasks.
LoopEngine also improves the policies under out-of-distribution object placements, so the gains are not specific to the object layouts used for collection.

\noindent\textbf{Comparison with expert supervision and value-based methods.}
Table~\ref{tab:franka} compares LoopEngine with methods that rely on expert supervision or a value model.
DAgger and Q-Planning improve some tasks, but all three methods lower the success rate on Toaster and Whiteboard, where the SFT policy already succeeds in most rollouts.
A likely reason is that their updates depend on expert actions or on a value model learned from sparse task results, and errors in either can degrade tasks that the policy already solves.
LoopEngine instead learns directly from the task results of its own successful and failed rollouts and improves all four tasks without expert supervision or a value model.

\noindent\textbf{Summary.} These results answer \textbf{RQ5} by showing that LoopEngine improves real-robot policies in both single-task and multitask settings without expert supervision or a value model.

\section{Conclusion}
We presented LoopEngine, a recursive post-training framework that efficiently improves a generalist policy from both its successful and failed rollouts using only binary task results.
LoopEngine uses successful rollouts as direct supervision and learns from failed rollouts through relative feedback with a cross-round reference, so it does not need a value model or a quality scorer.
Both forms of supervision are optimized in consecutive stages, and the updated policy is redeployed to collect the next round.
Experiments in simulation and on real robots show that LoopEngine consistently and efficiently improves generalist policies with different base models and scales to multiple tasks.

\bibliographystyle{ieeenat_fullname}
\bibliography{main}

\clearpage
\appendix
\begin{center}
  {\sffamily\bfseries\Large\color{PineInk}Appendix}
\end{center}
\section{Implementation and Training Details}
\label{sec:supp_implementation}

This section gives the full procedure of LoopEngine, its hyperparameters, and the rollout budget of the simulation experiments.

\noindent\textbf{Full procedure.}
Algorithm~\ref{alg:loopengine} summarizes the full procedure of LoopEngine with the notation of Section~\ref{sec:method}.
The reference of round $k=0$ omits the previous-round term.
When no decision receives relative feedback, the round runs only Stage~1 with $w=1$, so the successful rollouts still supervise the policy.

\begin{algorithm}[h]
\caption{LoopEngine}
\label{alg:loopengine}
\begin{algorithmic}
\Require $\pi_0$, conditions $\{c_j\}_{j=1}^{N}$, group size $K$, rounds $L$
\Ensure Policies $\pi_1,\ldots,\pi_L$
\For{$k=0,1,\ldots,L-1$}
    \State Collect $D_k$ by deploying $\pi_k$ $K$ times from each $c_j$
    \State Compute $\bar R_{k,j}^{(-i)}$ by Eq.~\eqref{eq:matched_reference} and $A_{k,j}^{(i)}$ by Eq.~\eqref{eq:group_advantage}
    \State Form $S_k$ by Eq.~\eqref{eq:success_set} and $C_k$ by Eq.~\eqref{eq:relative_set}
    \State \textbf{Stage 1} Maximize $J^{(1)}_k$ in Eq.~\eqref{eq:two_stage} from $\pi_k$
    \State $\pi_{k+1/2}\gets$ EMA policy of Stage 1
    \If{$C_k=\emptyset$}
        \State $\pi_{k+1}\gets\pi_{k+1/2}$
    \Else
        \State \textbf{Stage 2} Maximize $J^{(2)}_k$ in Eq.~\eqref{eq:two_stage} from $\pi_{k+1/2}$
        \State $\pi_{k+1}\gets$ EMA policy of Stage 2
    \EndIf
\EndFor
\end{algorithmic}
\end{algorithm}

\noindent\textbf{Trained parameters.}
LoopEngine keeps the pretrained backbone of the policy frozen and trains the flow-matching action expert in both stages.
The frozen backbone of $\pi_{0.5}$ consists of the SigLIP vision encoder and the Gemma language model of PaliGemma.
Its trained parameters are the action expert with the action projections and the flow-time MLP, which have about 0.43B parameters in total.
Long-WAM keeps the video expert, the VAE, the text encoder, and the proprioception encoder frozen and trains only the action expert.
The backbone is frozen, so $\pi_k$ and $\pi_\theta$ condition on the same backbone features at every decision and differ only in the action expert.
These features include the imagined future latents of Long-WAM.

\begin{table}[h]
\centering
\caption{
\textbf{Executed steps of the $\pi_{0.5}$ SFT policy on RoboTwin~2.0.}
Success rates (\%) are averaged over 50 tasks.
Decisions and Time give the average number of decisions and the average time of one rollout.
Bold marks the setting used for the SFT policy and all methods.
}
\label{tab:supp_executed_steps}
\small
\setlength{\tabcolsep}{5pt}
\resizebox{\ifdim\width>\linewidth\linewidth\else\width\fi}{!}{%
\begin{tabular}{cccccc}
\toprule
$E_u$ & \textbf{Clean} & \textbf{Randomized} & \textbf{Avg.} & \textbf{Decisions} & \textbf{Time (s)} \\
\midrule
50 & 68.12 & 69.96 & 69.04 & 6.9 & 48 \\
32 & 74.68 & 76.54 & 75.61 & 9.9 & 60 \\
25 & 79.78 & 81.04 & 80.41 & 11.6 & 67 \\
\textbf{16} & \textbf{82.78} & \textbf{84.52} & \textbf{83.65} & \textbf{17.2} & \textbf{92} \\
10 & 82.78 & 85.30 & 84.04 & 27.1 & 139 \\
\bottomrule
\end{tabular}%
}
\end{table}

\noindent\textbf{SFT policies.}
The SFT policy of $\pi_{0.5}$ is trained on the demonstrations for 5000 steps on LIBERO and for two epochs on RoboTwin~2.0.
The SFT policy of Long-WAM is trained for four epochs on RoboTwin~2.0.

\noindent\textbf{Ratio proxy.}
We draw $M=2$ flow times and noise samples for every decision and use the same samples for $\pi_k$ and $\pi_\theta$ in Eq.~\eqref{eq:ratio_proxy}.
New samples are drawn at every update.
The flow times follow the training distribution of each base model, which is a Beta distribution for $\pi_{0.5}$ and a shifted schedule for Long-WAM.
The loss of Long-WAM keeps the weighting of its training objective.
Eq.~\eqref{eq:flow_loss} sums only over the action dimensions of the robot, so the padded dimensions of $\pi_{0.5}$ do not enter the proxy.
We clip the logarithm of $\widehat r_u$ to $[-5,5]$ for numerical stability.

\noindent\textbf{Action horizon and executed steps.}
The action horizon $H$ follows each base model.
The $\pi_{0.5}$ policy uses $H=10$ and $E_u=5$ on LIBERO, and Long-WAM uses $H=32$ and $E_u=24$ on RoboTwin~2.0, which are their official deployment configurations.
RoboTwin~2.0 has no official configuration for $\pi_{0.5}$.
We evaluate the SFT policy with $H=50$ and different numbers of executed steps in Table~\ref{tab:supp_executed_steps}.
The success rate of the SFT policy drops as it executes more steps per decision.
The policy needs more decisions per rollout when it executes fewer steps, so every rollout takes more time.
Each round collects 40000 rollouts, so the time per rollout decides the cost of post-training.
We use $E_u=16$ for the SFT policy and all methods because it nearly reaches the success rate of $E_u=10$ and takes about two thirds of its time per rollout.

\noindent\textbf{Relative advantage.}
We use $A_{k,j}^{(i)}$ in Eq.~\eqref{eq:group_advantage} as a signed difference and do not divide it by the standard deviation of the results in the reference, so its magnitude shows how far the task result is from the reference.
The advantage lies in $[-1,1]$ and is a multiple of $1/3$ for $k=0$ and of $1/7$ for $k>0$ in our simulation experiments with $K=4$.
Dividing by the standard deviation would amplify the advantages of the groups whose results are almost identical because their standard deviation is small, and it is not possible when all results are identical because the standard deviation is zero.

\begin{table}[h]
\centering
\caption{
\textbf{Hyperparameters of LoopEngine in simulation.}
}
\label{tab:supp_hyperparameters}
\small
\begin{tabular*}{0.72\linewidth}{@{\extracolsep{\fill}}lc}
\toprule
\textbf{Hyperparameter} & \textbf{Value} \\
\midrule
\multicolumn{2}{l}{\textbf{\textit{Objective}}} \\
Group size $K$ & 4 \\
Clipping range $\kappa$ & 0.2 \\
Trust-region radius $\delta$ & $2.5\times10^{-4}$ \\
Penalty weight $\lambda$ & 0.1 \\
Flow samples per decision $M$ & 2 \\
\midrule
\multicolumn{2}{l}{\textbf{\textit{Training}}} \\
Optimizer & AdamW \\
AdamW $\beta_1$ and $\beta_2$ & 0.9 and 0.95 \\
Learning rate on LIBERO & $1\times10^{-5}$ \\
Learning rate on RoboTwin~2.0 & $5\times10^{-6}$ \\
Batch size & 64 \\
EMA decay & 0.999 \\
Maximum epochs of Stage~1 & 1 \\
Maximum epochs of Stage~2 & 4 \\
Updates averaged for early stopping & 50 \\
\bottomrule
\end{tabular*}
\end{table}

\noindent\textbf{Optimization.}
Both stages train the action expert with AdamW and a batch size of 64.
The learning rate is $1\times10^{-5}$ on LIBERO and $5\times10^{-6}$ on RoboTwin~2.0.
Stage~1 runs for at most one epoch over $S_k$.
Stage~2 starts from $\pi_{k+1/2}$ with a reinitialized optimizer and EMA policy and runs for at most four epochs over $C_k$.
A stage ends early once the average distance of its EMA policy over the last 50 updates reaches $\delta$.
Table~\ref{tab:supp_hyperparameters} lists all hyperparameters.
Both base models use the same hyperparameters, and the two benchmarks differ only in the learning rate.

\noindent\textbf{Rollout budget.}
Each round in simulation deploys the policy $K=4$ times from every initial condition and collects 8000 rollouts on LIBERO and 40000 rollouts on RoboTwin~2.0.
We post-train $\pi_{0.5}$ for 10 rounds on both benchmarks and Long-WAM for 5 rounds on RoboTwin~2.0.
The success-only and score-based baselines use the same budget as LoopEngine.

\begin{table}[!ht]
\centering
\caption{
\textbf{Variants of LoopEngine in Figure~\ref{fig:analysis}(a).}
Direct and Relative indicate direct supervision and relative feedback.
Stages gives the number of optimization stages in a round.
Redeploy indicates whether every round collects new rollouts.
Round $k=0$ has no previous round, so both references are identical in this round.
}
\label{tab:supp_variants}
\small
\setlength{\tabcolsep}{3pt}
\resizebox{\ifdim\width>\linewidth\linewidth\else\width\fi}{!}{%
\begin{tabular}{lccccc}
\toprule
\textbf{Variant} & \textbf{Direct} & \textbf{Relative} & \textbf{Reference} & \textbf{Stages} & \textbf{Redeploy} \\
\midrule
LoopEngine & \ding{51} & \ding{51} & Cross-round & 2 & \ding{51} \\
w/o Relative Feedback & \ding{51} & \ding{55} & -- & 1 & \ding{51} \\
w/o Direct Supervision & \ding{55} & \ding{51} & Cross-round & 1 & \ding{51} \\
Relative Feedback Only & \ding{55} & \ding{51} & Current-round & 1 & \ding{51} \\
w/o Cross-Round & \ding{51} & \ding{51} & Current-round & 2 & \ding{51} \\
Single Stage & \ding{51} & \ding{51} & Cross-round & 1 & \ding{51} \\
Fixed Rollouts & \ding{51} & \ding{51} & Current-round & 2 & \ding{55} \\
\bottomrule
\end{tabular}%
}
\end{table}

\noindent\textbf{Variants in the analysis.}
Table~\ref{tab:supp_variants} defines the variants of LoopEngine in Figure~\ref{fig:analysis}(a).
Every variant starts from the same SFT policy $\pi_0$ and uses the hyperparameters in Table~\ref{tab:supp_hyperparameters}.
Every variant trains on the same rollouts $D_0$ in round $k=0$, and every variant that redeploys collects 8000 rollouts in each later round.
Both references are identical in round $k=0$, so the variant without the cross-round reference and the variant with fixed rollouts are identical to LoopEngine in this round and share its $\pi_1$.
The variant without relative feedback runs only Stage~1 and is the success-only baseline in Table~\ref{tab:libero}.
The variant without direct supervision and the variant with relative feedback only run only Stage~2, which starts from $\pi_k$ and centers its trust region on $\pi_k$.
These two variants differ only in the reference and are therefore also identical in round $k=0$.
The single-stage variant mixes the updates of one epoch over $S_k$ and four epochs over $C_k$ in one stage with one optimizer, one EMA policy, and one trust region centered on $\pi_k$, so its maximum number of updates equals that of LoopEngine.
Section~\ref{sec:supp_trust_region} compares this variant with a single stage that has a doubled radius.
The variant with fixed rollouts collects rollouts only with $\pi_0$ and runs both stages on them in every round.
Its reference therefore contains only the task results of these rollouts, and its ratio proxy is relative to the policy at the start of each round as in LoopEngine.
Continued SFT keeps training the whole SFT policy on the demonstrations with the same recipe, and Figure~\ref{fig:analysis}(a) shows its policies after 10k, 15k, and 20k steps in total at rounds 1, 2, and 3.

\FloatBarrier
\section{Analysis of the Cross-Round Reference}
\label{sec:supp_reference}

This section derives the three properties of the cross-round reference that Section~\ref{sec:supervision} states.
The reference leaves the expected update unchanged, the expected update of every group follows the gradient of its success probability, and the reference is more accurate than a current-round reference when the policy changes little between rounds.
These properties hold for the policy gradient at $\pi_k$ with the likelihood ratio in place of the ratio proxy.
We also measure the accuracy of both references on the LIBERO rollouts of LoopEngine, where the mean squared advantage is 12.4\% lower under the cross-round reference on average over the rounds.
We analyze the policy gradient of the success probability from one initial condition $c_j$ in round $k$ and omit the index $j$.
The policy $\pi_\theta$ produces independent rollouts $\tau^{(1)},\ldots,\tau^{(K)}$ with task results $R^{(i)}\in\{0,1\}$, and $\rho(\theta)=\mathbb{E}[R(\tau)]$ denotes its success probability from $c_j$ with $0<\rho<1$.
This probability is the term of $c_j$ in Eq.~\eqref{eq:deployment_objective}, and the empirical success rate $p_k$ of the group is its estimate from the $K$ rollouts.
All expectations are taken over the rollouts of round $k$ given the policy and the task results of the previous round.
The score of a rollout is $\psi^{(i)}=\nabla_\theta\log p_{\pi_\theta}(\tau^{(i)}\mid c_j)$ and satisfies $\mathbb{E}[\psi^{(i)}]=0$ and $\mathbb{E}[R^{(i)}\psi^{(i)}]=\nabla_\theta\rho$.
Stage~2 maximizes the clipped objective in Eq.~\eqref{eq:clipped_objective} with $z=A_u$.
All decisions of a rollout share one advantage.
The ratio equals one at $\pi_k$ and the clipping is inactive there, so the gradient of this objective at $\pi_k$ sums to $A^{(i)}\psi^{(i)}$ over the decisions of rollout $i$ when the likelihood ratio replaces the ratio proxy in Eq.~\eqref{eq:ratio_proxy}.
The update of the group is therefore
\begin{equation}
\Delta=\sum_{i=1}^{K}A^{(i)}\psi^{(i)},
\qquad
A^{(i)}=R^{(i)}-\bar R^{(-i)}.
\label{eq:supp_update}
\end{equation}

\noindent\textbf{The expected update is unchanged.}
The reference $\bar R^{(-i)}$ depends only on the other current rollouts and on the task results of the previous round, so it is independent of $\tau^{(i)}$.
This gives $\mathbb{E}[\bar R^{(-i)}\psi^{(i)}]=\mathbb{E}[\bar R^{(-i)}]\,\mathbb{E}[\psi^{(i)}]=0$ and
\begin{equation}
\mathbb{E}[\Delta]=\sum_{i=1}^{K}\mathbb{E}[R^{(i)}\psi^{(i)}]=K\,\nabla_\theta\rho.
\label{eq:supp_unbiased}
\end{equation}
The cross-round reference and the current-round reference therefore give the same expected update.

\noindent\textbf{The expected update of every group follows the gradient of its success probability.}
The reference is an average of binary task results and lies in $[0,1]$, so $A^{(i)}\geq0$ when $R^{(i)}=1$ and $A^{(i)}\leq0$ when $R^{(i)}=0$.
The score of a rollout with a given task result satisfies
\begin{equation}
\mathbb{E}[\psi\mid R=1]=\frac{\nabla_\theta\rho}{\rho},
\quad
\mathbb{E}[\psi\mid R=0]=-\frac{\nabla_\theta\rho}{1-\rho}.
\label{eq:supp_conditional_score}
\end{equation}
The rollouts are independent, so the expected update given the task results of the group is
\begin{equation}
\begin{aligned}
\mathbb{E}\big[\Delta\mid R^{(1)},\ldots,R^{(K)}\big]
&=\beta\,\nabla_\theta\rho,\\
\beta
&=\frac{1}{\rho}\sum_{i:R^{(i)}=1}A^{(i)}\\
&\quad+\frac{1}{1-\rho}\sum_{i:R^{(i)}=0}\big|A^{(i)}\big|.
\end{aligned}
\label{eq:supp_conditional_update}
\end{equation}
The coefficient $\beta$ is nonnegative for every reference, so the expected update follows the gradient of the success probability for every combination of task results.
The two references differ only in $\beta$.
The current-round reference gives $A^{(i)}=0$ and $\beta=0$ in every group with identical results.
Let $p_{k-1}$ denote the empirical success rate of the group in the previous round.
The cross-round reference gives $A^{(i)}=K(1-p_{k-1})/(2K-1)$ when all rollouts succeed and $A^{(i)}=-Kp_{k-1}/(2K-1)$ when all rollouts fail, so that
\begin{equation}
\beta=
\begin{cases}
\dfrac{K^2\,(1-p_{k-1})}{(2K-1)\,\rho} & \text{if all rollouts succeed},\\[10pt]
\dfrac{K^2\,p_{k-1}}{(2K-1)\,(1-\rho)} & \text{if all rollouts fail}.
\end{cases}
\label{eq:supp_beta}
\end{equation}
A group with identical current results therefore contributes an expected update along $\nabla_\theta\rho$ whenever these results differ from those of the previous round.
Figure~\ref{fig:analysis}(b) reports the percentage of groups that receive relative feedback under each reference.

\begin{table}[h]
\centering
\caption{
\textbf{Mean squared advantage of the two references.}
Values are multiplied by $10^{2}$ and computed on the LIBERO rollouts of LoopEngine.
Reduction gives how much lower the value of the cross-round reference is.
The last row averages each column over the rounds before rounding.
}
\label{tab:supp_reference_mse}
\small
\setlength{\tabcolsep}{3pt}
\begin{tabular*}{0.72\linewidth}{@{\extracolsep{\fill}}cccc}
\toprule
\textbf{Round} $k$ & \textbf{Current-round} & \textbf{Cross-round} & \textbf{Reduction (\%)} \\
\midrule
1 & 3.62 & 3.15 & 13.0 \\
2 & 2.72 & 2.38 & 12.7 \\
3 & 2.24 & 1.97 & 11.8 \\
4 & 1.62 & 1.44 & 11.2 \\
5 & 1.49 & 1.29 & 13.5 \\
6 & 1.02 & 0.92 & 9.8 \\
7 & 0.94 & 0.81 & 14.2 \\
8 & 0.62 & 0.55 & 12.3 \\
9 & 0.64 & 0.56 & 12.6 \\
\midrule
Average & 1.66 & 1.45 & 12.4 \\
\bottomrule
\end{tabular*}
\end{table}

\noindent\textbf{The cross-round reference is more accurate when the policy changes little.}
For a baseline $b$ that is independent of the rollout, the second moment of one term of Eq.~\eqref{eq:supp_update} is
\begin{equation}
\begin{aligned}
\mathbb{E}\big[(R-b)^2\|\psi\|^2\big]
={}&\mathbb{E}\big[(R-b^\star)^2\|\psi\|^2\big]\\
&+\mathbb{E}\big[(b-b^\star)^2\big]\,\mathbb{E}\|\psi\|^2,
\end{aligned}
\label{eq:supp_variance}
\end{equation}
where $b^\star=\mathbb{E}[R\|\psi\|^2]/\mathbb{E}\|\psi\|^2$ is the optimal baseline.
This second moment therefore grows with the mean squared error of the reference with respect to $b^\star$.
The optimal baseline equals the success probability $\rho_k$ of the current policy when $\|\psi\|^2$ does not depend on the task result, and we use $\rho_k$ in its place.
Let $\rho_{k-1}$ denote the success probability of the previous policy and $\sigma_k^2=\rho_k(1-\rho_k)$.
We treat the task results of the previous round as $K$ independent draws with success probability $\rho_{k-1}$, and the mean squared errors below also average over these draws.
The current-round reference is unbiased with mean squared error $\sigma_k^2/(K-1)$.
The cross-round reference has bias $K(\rho_{k-1}-\rho_k)/(2K-1)$ and mean squared error
\begin{equation}
\frac{K^2(\rho_k-\rho_{k-1})^2+(K-1)\,\sigma_k^2+K\,\sigma_{k-1}^2}{(2K-1)^2}.
\label{eq:supp_mse}
\end{equation}
This error equals $\sigma_k^2/(2K-1)$ when $\rho_{k-1}=\rho_k$, which is $(K-1)/(2K-1)$ times the error of the current-round reference.
With $\sigma_{k-1}^2\approx\sigma_k^2$ the cross-round reference has the lower mean squared error when
\begin{equation}
|\rho_k-\rho_{k-1}|<\sqrt{\frac{2K-1}{K(K-1)}\,\rho_k(1-\rho_k)}.
\label{eq:supp_condition}
\end{equation}
The bound equals $0.23$ for $K=4$ and $\rho_k=0.9$.

\noindent\textbf{Measuring the accuracy of a reference.}
The mean squared error of a reference can be measured from the task results.
Because the reference is independent of the rollout it evaluates, the mean squared advantage satisfies
\begin{equation}
\mathbb{E}\big[(R-b)^2\big]=\sigma_k^2+\mathbb{E}\big[(b-\rho_k)^2\big].
\label{eq:supp_measured}
\end{equation}
The first term does not depend on the reference, so the reference with the lower mean squared advantage on the same rollouts has the lower mean squared error.
Table~\ref{tab:supp_reference_mse} compares the two references on the LIBERO rollouts of LoopEngine in rounds 1 to 9.
The mean squared advantage is lower under the cross-round reference in every round, and the reduction is 12.4\% on average over the rounds.
The reduction would be $1/(2K-1)$ if the success probability did not change between rounds, and this fraction is 14.3\% for $K=4$.
The change of the policy between rounds therefore costs about two percentage points, and the cross-round reference is the more accurate reference in our experiments.

\FloatBarrier
\section{Two Stages and the Trust Region}
\label{sec:supp_trust_region}

Each stage of LoopEngine has its own trust region in Eq.~\eqref{eq:two_stage}, whereas the single-stage variant in Section~\ref{sec:exp_analysis} keeps both forms of supervision inside one trust region centered on $\pi_k$.
LoopEngine can therefore move the policy further in a round than the single-stage variant.
This section shows on LIBERO that LoopEngine remains better than a single stage that moves the policy further in every round.

\begin{figure}[!htbp]
\centering
\includegraphics[width=0.62\linewidth]{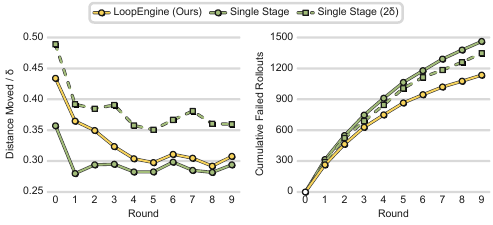}
\caption{
\textbf{Two stages and the trust region on LIBERO.}
The left panel shows the distance $d(\pi_{k+1};\pi_k)$ moved in round $k$ in units of the original radius $\delta$.
The right panel shows the failed rollouts collected from round 1 to round $k$.
}
\label{fig:supp_trust_region}
\end{figure}

\noindent\textbf{Two stages move the policy further.}
No stage of LoopEngine or of the single-stage variant ends early, and the average distance of the EMA policy over the last 50 updates stays below $0.37\,\delta$ in every stage.
The radius $\delta$ therefore acts through the penalty $\lambda d/\delta$ in Eq.~\eqref{eq:two_stage}, and a larger radius gives a weaker penalty that lets the policy move further.
Figure~\ref{fig:supp_trust_region} shows the distance $d(\pi_{k+1};\pi_k)$ of Eq.~\eqref{eq:velocity_distance} that LoopEngine and its variants move in every round, measured on the same decisions from the rollouts $D_k$ of LoopEngine.
LoopEngine moves 19\% to 30\% further than the single-stage variant in rounds 0 to 2 and 4\% to 10\% further in the later rounds.

\begin{table}[t]
\centering
\caption{
\textbf{Single stage with a doubled trust region on LIBERO.}
Success is the success rate (\%) of $\pi_k$ in evaluation, and Failures is the number of failed rollouts among the 8000 rollouts that $\pi_k$ collects.
Ours, Single, and $2\delta$ denote LoopEngine, the single-stage variant, and the single stage with the doubled radius.
The failures are counted for the rollouts that $\pi_1$ to $\pi_9$ collect.
}
\label{tab:supp_2delta}
\small
\setlength{\tabcolsep}{4pt}
\begin{tabular*}{0.72\linewidth}{@{\extracolsep{\fill}}ccccccc}
\toprule
& \multicolumn{3}{c}{\textbf{Success (\%)}} & \multicolumn{3}{c}{\textbf{Failures}} \\
\cmidrule(lr){2-4}\cmidrule(lr){5-7}
$k$ & \textbf{Ours} & \textbf{Single} & $\mathbf{2\delta}$ & \textbf{Ours} & \textbf{Single} & $\mathbf{2\delta}$ \\
\midrule
1  & 96.65 & 96.00 & 96.45 & 264 & 315 & 290 \\
2  & 97.75 & 96.55 & 97.50 & 200 & 233 & 234 \\
3  & 98.05 & 97.60 & 98.05 & 165 & 199 & 164 \\
4  & 98.45 & 97.70 & 98.15 & 120 & 164 & 158 \\
5  & 98.70 & 98.45 & 98.70 & 116 & 153 & 160 \\
6  & 98.95 & 98.65 & 98.85 &  80 & 114 & 107 \\
7  & 99.35 & 99.00 & 99.10 &  75 & 113 &  72 \\
8  & 99.40 & 98.85 & 99.10 &  56 &  88 &  75 \\
9  & 99.55 & 99.20 & 99.05 &  59 &  83 &  88 \\
10 & 99.70 & 99.35 & 99.05 & -- & -- & -- \\
\midrule
Total & & & & 1135 & 1462 & 1348 \\
\bottomrule
\end{tabular*}
\end{table}

\noindent\textbf{A larger trust region does not replace two stages.}
We repeat the single-stage variant with the radius doubled to $2\delta=5\times10^{-4}$, which halves its penalty, and keep all other settings.
This variant visits every decision as often as LoopEngine does and makes 7501 updates in round 0, whereas LoopEngine makes 7504.
It moves the policy 7\% to 25\% further than LoopEngine in every round.
Table~\ref{tab:supp_2delta} compares LoopEngine and the two variants by the success rate of $\pi_k$ in evaluation and by the number of failed rollouts among the 8000 rollouts that $\pi_k$ collects.
LoopEngine fails in 1135 of the 72000 rollouts that $\pi_1$ to $\pi_9$ collect, the single stage with the doubled radius fails in 1348, and the single-stage variant fails in 1462.
The doubled radius therefore closes 35\% of the gap between the single-stage variant and LoopEngine.
About two thirds of this gap lies in the Long suite.
On the Long suite the doubled radius removes 34 of the 215 additional failures of the single-stage variant and still fails 181 times more than LoopEngine.
On the other three suites it removes 80 of the 112 additional failures.
In evaluation over $\pi_1$ to $\pi_{10}$ the single stage with the doubled radius succeeds in 53 more of the 20000 episodes than the single-stage variant and in 51 fewer than LoopEngine.
LoopEngine reaches 99.70\% with its final policy $\pi_{10}$, whereas the single stage reaches 99.35\% with the original radius and 99.05\% with the doubled radius.

\noindent\textbf{Summary.}
A larger trust region explains most of the advantage of two stages on the Spatial, Object, and Goal suites, whereas the advantage on the Long suite remains.
LoopEngine still fails in fewer rollouts in total and reaches a higher final success rate than a single stage that moves the policy further in every round.
A single stage is therefore less effective than the two stages of LoopEngine both when it moves the policy less and when it moves the policy further.
This result supports the two-stage optimization of LoopEngine.

\FloatBarrier
\section{Real-World Experiment Details}
\label{sec:supp_real}

\noindent\textbf{Platforms.}
The Franka platform has one Franka arm with a gripper, a third-person RealSense D435i camera, and a wrist RealSense D405 camera.
The AgileX PiPER platform has two PiPER arms with grippers, one third-person RealSense D435i camera, and two wrist RealSense D435i cameras.
We collect 100 demonstrations per task with a SpaceMouse on the Franka platform and by leader-follower teleoperation on the PiPER platform.
The policy runs at 10~Hz with $H=10$ and $E_u=5$ on the Franka platform and at 30~Hz with $H=50$ and $E_u=50$ on the PiPER platform.

\begin{figure*}[!htbp]
    \centering
    \includegraphics[width=\textwidth]{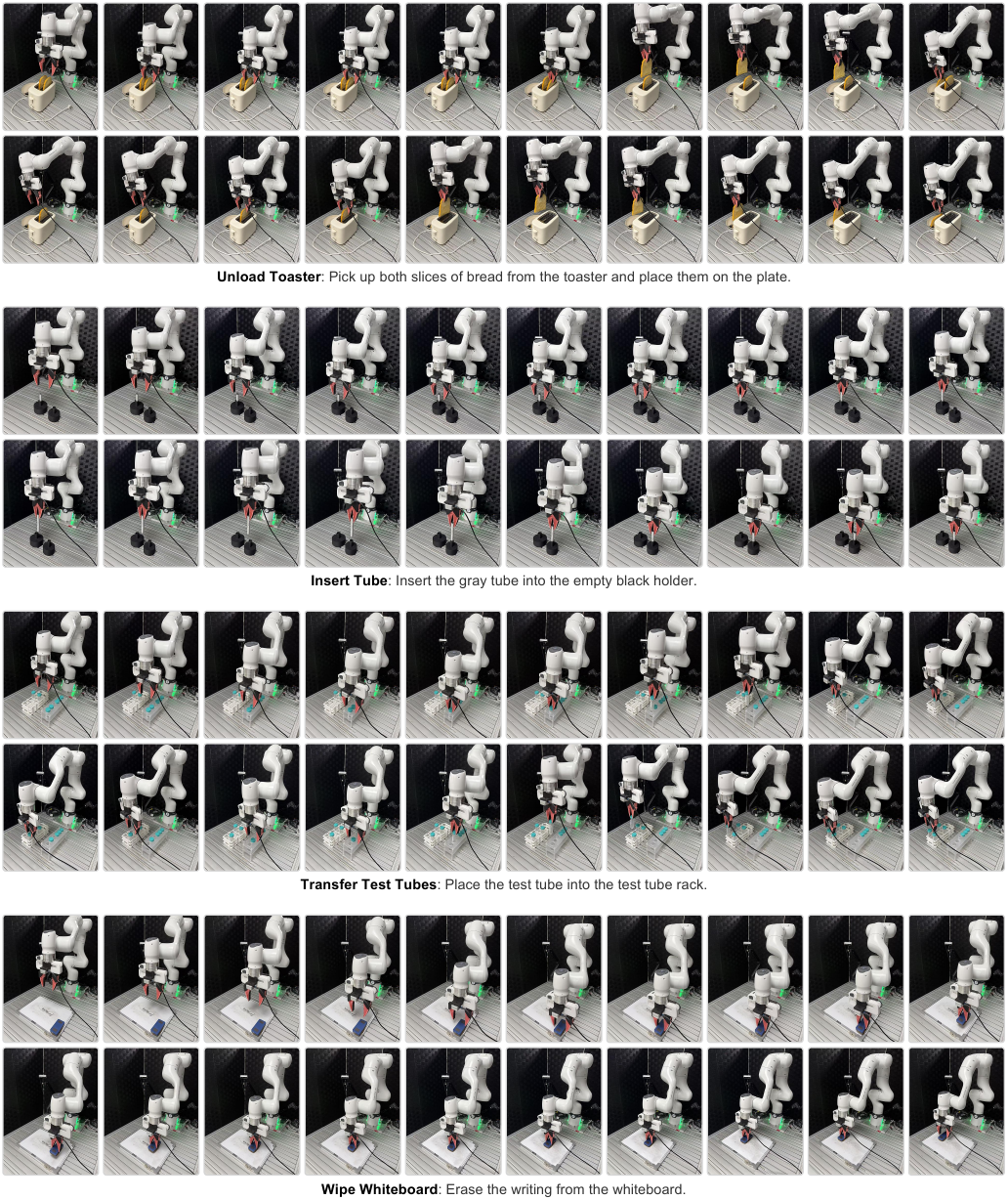}
    \caption{
    \textbf{Demonstrations of the real-world tasks on the Franka platform.}
}
\label{fig:supp_franka_tasks}
\end{figure*}

\begin{figure*}[!htbp]
    \centering
    \includegraphics[width=\textwidth]{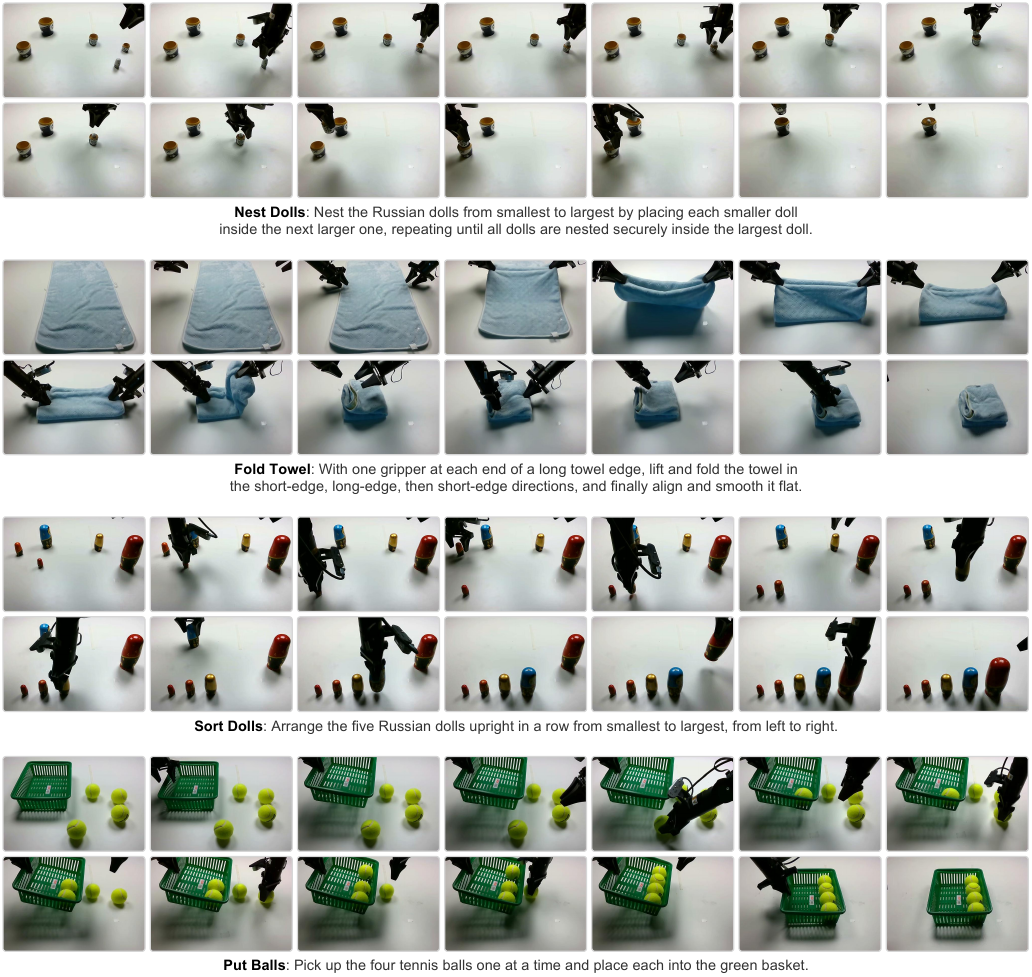}
    \caption{
        \textbf{Demonstrations of the real-world tasks on the AgileX PiPER platform.}
    }
    \label{fig:supp_piper_tasks}
\end{figure*}

\noindent\textbf{Tasks.}
Figure~\ref{fig:supp_franka_tasks} and Figure~\ref{fig:supp_piper_tasks} show one demonstration of each task with its instruction.

\begin{table}[h]
\centering
\caption{
\textbf{Success criteria of the real-world tasks.}
}
\label{tab:supp_real_tasks}
\small
\begin{tabular}{p{0.30\columnwidth}p{0.59\columnwidth}}
\toprule
\textbf{Task} & \textbf{Success criterion} \\
\midrule
\multicolumn{2}{l}{\textbf{\textit{Franka}}} \\
Transfer Test Tubes & The two test tubes are moved one at a time, and both stand in their designated slots of the rack. \\
Unload Toaster & The two slices of bread are moved one at a time, and both lie on the plate. \\
Wipe Whiteboard  & No writing remains on the whiteboard. \\
Insert Tube & The gray tube stands in the empty black holder. \\
\midrule
\multicolumn{2}{l}{\textbf{\textit{AgileX PiPER}}} \\
Nest Dolls & All dolls are nested inside the largest doll. \\
Fold Towel & The towel is folded three times and lies flat. \\
Sort Dolls & The five dolls stand upright in a row from smallest to largest. \\
Put Balls & All four tennis balls are in the basket. \\
\bottomrule
\end{tabular}
\end{table}

\noindent\textbf{Task results.}
Table~\ref{tab:supp_real_tasks} lists the success criterion of each task.
The operator checks this criterion at the end of each rollout and records the binary task result.
LoopEngine uses no other label.

\noindent\textbf{Post-training.}
LoopEngine runs for two rounds on both platforms.
It collects 20 rollouts per task in total on the PiPER platform and 60 rollouts per task in total on the Franka platform.
The multitask setting on the PiPER platform collects the same number of rollouts per task and post-trains one policy on the rollouts of all four tasks.
Table~\ref{tab:supp_hyperparameters_real} lists the hyperparameters of the real-world experiments, which use the learning rate of LIBERO and differ from the simulation experiments in the number of rounds and the group size.
Both rounds use the same object layouts.

\begin{table}[h]
\centering
\caption{
\textbf{Hyperparameters of LoopEngine in the real-world experiments.}
}
\label{tab:supp_hyperparameters_real}
\small
\begin{tabular*}{0.72\linewidth}{@{\extracolsep{\fill}}lcc}
\toprule
\textbf{Hyperparameter} & \textbf{Franka} & \textbf{PiPER} \\
\midrule
\multicolumn{3}{l}{\textbf{\textit{Rollouts}}} \\
Rounds & 2 & 2 \\
Group size $K$ & 5 & 10 \\
Object layouts per task & 6 & 1 \\
Rollouts per task in each round & 30 & 10 \\
\midrule
\multicolumn{3}{l}{\textbf{\textit{Objective}}} \\
Clipping range $\kappa$ & \multicolumn{2}{c}{0.2} \\
Trust-region radius $\delta$ & \multicolumn{2}{c}{$2.5\times10^{-4}$} \\
Penalty weight $\lambda$ & \multicolumn{2}{c}{0.1} \\
Flow samples per decision $M$ & \multicolumn{2}{c}{2} \\
\midrule
\multicolumn{3}{l}{\textbf{\textit{Training}}} \\
Optimizer & \multicolumn{2}{c}{AdamW} \\
AdamW $\beta_1$ and $\beta_2$ & \multicolumn{2}{c}{0.9 and 0.95} \\
Learning rate & \multicolumn{2}{c}{$1\times10^{-5}$} \\
Batch size & \multicolumn{2}{c}{64} \\
EMA decay & \multicolumn{2}{c}{0.999} \\
Maximum epochs of Stage~1 & \multicolumn{2}{c}{1} \\
Maximum epochs of Stage~2 & \multicolumn{2}{c}{4} \\
Updates averaged for early stopping & \multicolumn{2}{c}{50} \\
\bottomrule
\end{tabular*}
\end{table}

\begin{table*}[t]
\centering
\caption{
\textbf{Success rates (\%) on the PiPER tasks.}
The table lists the values that Figure~\ref{fig:real-rsi} plots and adds the result of the multitask policy on each task.
Each result of a task is measured with 20 trials.
The two average columns correspond to the Average and Multi-Task groups of Figure~\ref{fig:real-rsi}.
The error bars in Figure~\ref{fig:real-rsi} show the binomial standard error.
}
\label{tab:supp_piper}
\small
\setlength{\tabcolsep}{4pt}
\resizebox{\ifdim\width>\linewidth\linewidth\else\width\fi}{!}{%
\begin{tabular}{lcccccccccc}
\toprule
 & \multicolumn{5}{c}{\textbf{Single-task policies}} & \multicolumn{5}{c}{\textbf{Multitask policy}} \\
\cmidrule(lr){2-6}\cmidrule(lr){7-11}
\textbf{Policy} & \textbf{Nest Dolls} & \textbf{Fold Towel} & \textbf{Sort Dolls} & \textbf{Put Balls} & \textbf{Avg.} & \textbf{Nest Dolls} & \textbf{Fold Towel} & \textbf{Sort Dolls} & \textbf{Put Balls} & \textbf{Avg.} \\
\midrule
\multicolumn{11}{l}{\textbf{\textit{Standard placements}}} \\
$\pi_{0.5}$ & 65.0 & 80.0 & 45.0 & 90.0 & 70.0 & 65.0 & 100.0 & 95.0 & 95.0 & 88.8 \\
\quad + LoopEngine & 95.0 & 100.0 & 90.0 & 95.0 & 95.0 & 80.0 & 100.0 & 100.0 & 100.0 & 95.0 \\
Long-WAM & 55.0 & 80.0 & 100.0 & 15.0 & 62.5 & 0.0 & 80.0 & 85.0 & 70.0 & 58.8 \\
\quad + LoopEngine & 65.0 & 100.0 & 100.0 & 45.0 & 77.5 & 0.0 & 95.0 & 100.0 & 100.0 & 73.8 \\
\midrule
\multicolumn{11}{l}{\textbf{\textit{Out-of-distribution placements}}} \\
$\pi_{0.5}$ & 20.0 & 55.0 & 30.0 & 30.0 & 33.8 & 25.0 & 55.0 & 50.0 & 90.0 & 55.0 \\
\quad + LoopEngine & 65.0 & 95.0 & 80.0 & 80.0 & 80.0 & 45.0 & 75.0 & 70.0 & 95.0 & 71.3 \\
Long-WAM & 55.0 & 45.0 & 90.0 & 5.0 & 48.8 & 0.0 & 50.0 & 65.0 & 60.0 & 43.8 \\
\quad + LoopEngine & 65.0 & 70.0 & 100.0 & 25.0 & 65.0 & 0.0 & 60.0 & 100.0 & 70.0 & 57.5 \\
\bottomrule
\end{tabular}%
}
\end{table*}

\noindent\textbf{Compared methods on the Franka platform.}
DAgger, RL Token, and Q-Planning start from the same SFT policy as LoopEngine, and every method collects 60 rollouts per task.
For DAgger a human expert intervenes with the SpaceMouse when the policy is about to fail, and the policy is trained on the demonstrations and the corrected rollouts.
Q-Planning keeps the SFT policy frozen and trains a value model on the demonstrations.
Each executed action is the value-weighted average of several actions sampled from the policy.
Each of its two rounds collects rollouts in this way and then updates the value model on the successful and failed rollouts.
RL Token keeps the SFT policy frozen and trains a small actor and a value model online on the RL token of the policy.
RL Token and Q-Planning use the binary task result as the reward.

\noindent\textbf{Evaluation.}
Each PiPER policy is evaluated with 20 trials per task under standard object placements and another 20 trials per task under out-of-distribution object placements.
Each Franka policy is evaluated with 150 trials per task that are split evenly over three seeds.

\begin{figure*}[!htbp]
\centering
\includegraphics[width=0.86\textwidth]{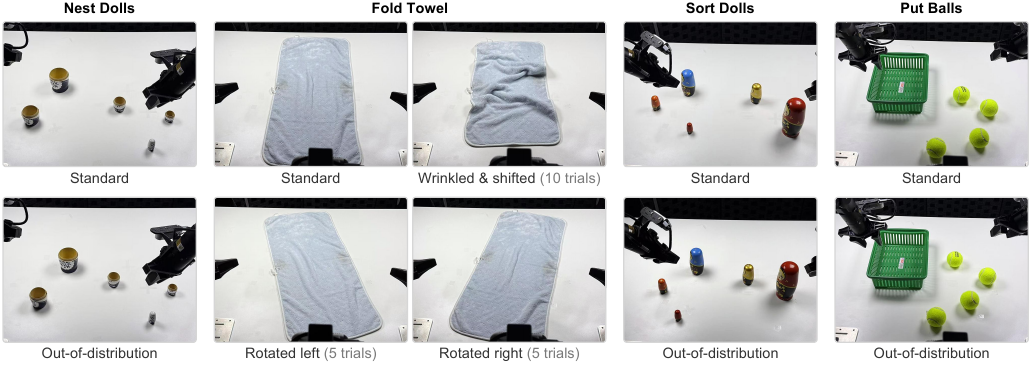}
\caption{
\textbf{Standard and out-of-distribution object placements of the PiPER tasks.}
We show one standard placement and the out-of-distribution placements of each task.
}
\label{fig:supp_ood}
\end{figure*}

Figure~\ref{fig:supp_ood} shows the standard and the out-of-distribution object placements of each task.
The out-of-distribution placements change the positions of the objects, and Fold Towel uses a wrinkled and shifted towel in 10 trials and a rotated towel in the other 10 trials.

\noindent\textbf{PiPER results.}
Table~\ref{tab:supp_piper} lists the success rates of Figure~\ref{fig:real-rsi}.

\section{Effect of the Group Size}
\label{sec:supp_group_size}

The simulation experiments use a group size of $K=4$, and this section repeats the post-training of $\pi_{0.5}$ on LIBERO with $K=2$ and $K=8$ from the same SFT policy.
Table~\ref{tab:supp_group_size} reports the success rate of $\pi_k$ in every round.
LoopEngine improves the SFT policy from 95.60\% to at least 99.10\% with all three group sizes.
The group size $K=4$ reaches the highest final success rate of 99.70\%, and it is the highest or tied for the highest in every round after the first.
The success rate increases in every round with $K=4$ and $K=8$, whereas it decreases in three rounds with $K=2$.
The cross-round reference of a group with $K=2$ averages three task results, so the relative feedback of each group is less accurate, which is consistent with Eq.~\eqref{eq:supp_mse}.

\begin{table}[H]
\centering
\caption{
\textbf{Success rate (\%) on LIBERO for different group sizes.}
Each column post-trains $\pi_{0.5}$ with LoopEngine from the same SFT policy $\pi_0$, and $K=4$ is the group size of the simulation experiments.
}
\label{tab:supp_group_size}
\small
\begin{tabular*}{0.72\linewidth}{@{\extracolsep{\fill}}cccc}
\toprule
$k$ & $\boldsymbol{K=2}$ & $\boldsymbol{K=4}$ & $\boldsymbol{K=8}$ \\
\midrule
0  & 95.60 & 95.60 & 95.60 \\
1  & 96.45 & 96.65 & \textbf{96.90} \\
2  & 97.10 & \textbf{97.75} & 97.45 \\
3  & \textbf{98.05} & \textbf{98.05} & 97.90 \\
4  & 97.95 & \textbf{98.45} & 98.35 \\
5  & 98.45 & \textbf{98.70} & 98.60 \\
6  & 98.40 & \textbf{98.95} & 98.75 \\
7  & 98.65 & \textbf{99.35} & 99.10 \\
8  & 99.20 & \textbf{99.40} & 99.20 \\
9  & 98.85 & \textbf{99.55} & 99.25 \\
10 & 99.10 & \textbf{99.70} & 99.30 \\
\bottomrule
\end{tabular*}
\end{table}

\section{Comparison with RIPT-VLA}
\label{sec:supp_ript}

RIPT-VLA~\cite{tan2025interactive} applies group comparison of binary task results to the online reinforcement learning of VLA policies.
We post-train $\pi_{0.5}$ with RIPT-VLA on RoboTwin~2.0 from the same SFT policy for 10 rounds, and Table~\ref{tab:supp_ript} compares it with LoopEngine in every round.
RIPT-VLA reaches 88.92\% after 10 rounds and outperforms the success-only and score-based baselines in Table~\ref{tab:robotwin}.
LoopEngine combines group comparison with direct supervision from all successful rollouts and with the cross-round reference, and it has the higher success rate in every round and reaches 89.34\%.

\begin{table}[H]
\centering
\caption{
\textbf{Comparison with RIPT-VLA on RoboTwin~2.0.}
Both methods post-train $\pi_{0.5}$ from the same SFT policy $\pi_0$, and each value is the success rate (\%) of $\pi_k$ averaged over the clean and the randomized setting.
}
\label{tab:supp_ript}
\small
\begin{tabular*}{0.72\linewidth}{@{\extracolsep{\fill}}ccc}
\toprule
$k$ & \textbf{RIPT-VLA}~\cite{tan2025interactive} & \textbf{LoopEngine (Ours)} \\
\midrule
0  & 83.65 & 83.65 \\
1  & 84.32 & \textbf{85.70} \\
2  & 85.03 & \textbf{85.79} \\
3  & 85.84 & \textbf{86.26} \\
4  & 86.45 & \textbf{87.50} \\
5  & 86.32 & \textbf{87.84} \\
6  & 87.17 & \textbf{88.43} \\
7  & 87.49 & \textbf{88.89} \\
8  & 87.97 & \textbf{88.78} \\
9  & 88.43 & \textbf{89.19} \\
10 & 88.92 & \textbf{89.34} \\
\bottomrule
\end{tabular*}
\end{table}

\Needspace{0.42\textheight}
\section{LoopEngine as a Data Engine}
\label{sec:supp_data_engine}

The rollouts that LoopEngine collects are also training data for a new policy.
We fine-tune $\pi_{0.5}$ on 1693 successful rollouts of the last round on LIBERO and compare it with the same model fine-tuned on the 1693 demonstrations with the same recipe.
We sample the successful rollouts at random so that every task has as many rollouts as demonstrations.
Table~\ref{tab:supp_data_engine} reports both policies at the same numbers of training steps.
The policy trained on the rollouts has the higher average success rate at every number of steps and reaches 99.1\% after 20k steps, whereas the policy trained on the demonstrations stays near 96\%.
LoopEngine therefore works as a data engine that drives the training of new policies in addition to improving the deployed policy.

\begin{table}[H]
\centering
\caption{
\textbf{Success rates (\%) on LIBERO for two sources of training data.}
Both policies are fine-tuned from the same $\pi_{0.5}$ model with the same recipe and evaluated after the same numbers
of steps.
}
\label{tab:supp_data_engine}
\small
\setlength{\tabcolsep}{4pt}
\resizebox{\ifdim\width>\linewidth\linewidth\else\width\fi}{!}{%
\begin{tabular}{lccccccc}
\toprule
\textbf{Training data} & \textbf{Episodes} & \textbf{Steps} & \textbf{Spatial} & \textbf{Object} & \textbf{Goal} & \textbf{Long} & \textbf{Avg.} \\
\midrule
Demonstrations & 1693 & 5k  & 98.2 & 99.4 & 95.6 & 89.2 & 95.6 \\
               &      & 10k & 99.4 & 99.8 & 95.2 & 90.6 & 96.3 \\
               &      & 15k & 98.2 & 98.0 & 97.0 & 89.6 & 95.7 \\
               &      & 20k & 99.2 & 97.8 & 98.2 & 88.8 & 96.0 \\
\midrule
Rollouts of the last round & 1693 & 5k  & 100.0 & 98.2 & 98.8 & 89.8 & 96.7 \\
                           &      & 10k & 100.0 & 98.8 & 99.0 & 93.4 & 97.8 \\
                           &      & 15k & 100.0 & 99.2 & 99.2 & 96.8 & 98.8 \\
                           &      & 20k & 99.8  & 99.2 & 99.6 & 97.6 & 99.1 \\
\bottomrule
\end{tabular}%
}
\end{table}

\FloatBarrier

\end{document}